\documentclass[conference]{IEEEtran}
\IEEEoverridecommandlockouts

\PassOptionsToPackage{numbers,sort&compress}{natbib}
\usepackage[utf8]{inputenc}
\usepackage[T1]{fontenc}
\usepackage{amsmath,amssymb,amsfonts}
\usepackage{graphicx}
\usepackage{textcomp}
\usepackage{xcolor}
\usepackage[most]{tcolorbox}
\usepackage{hyperref}
\definecolor{darkblue}{rgb}{0,0,0.5}
\hypersetup{colorlinks=true, linkcolor=darkblue, citecolor=darkblue, urlcolor=darkblue}
\usepackage{xspace}
\usepackage{booktabs}
\usepackage{multirow}
\usepackage{microtype}
\usepackage{natbib}
\usepackage{pifont}
\usepackage[ruled,vlined,linesnumbered]{algorithm2e}
\SetAlFnt{\scriptsize}
\SetAlgoNoEnd
\DontPrintSemicolon
\SetArgSty{textup}

\SetCommentSty{AlgCommentSty}
\SetKwComment{tcp}{// }{}
\SetKwFunction{Assess}{Assess}
\usepackage{pgfplots}
\usepackage{pgfplotstable}
\usepackage{makecell}
\usepackage{colortbl}
\usepackage{hhline}
\pgfplotsset{compat=1.18}
\pgfplotsset{every axis title shift=0pt, title style={inner sep=0.5pt}, xlabel shift=-3pt, ylabel shift=-3pt, axis line style={black, line width=0.6pt}}
\usepgfplotslibrary{groupplots,fillbetween}
\usetikzlibrary{patterns,calc}
\newcommand{\figfont}{\fontsize{6}{7}\selectfont}
\tikzset{hatchlines/.style={postaction={pattern=north east lines, pattern color=white}}, hatchdots/.style={postaction={pattern=crosshatch dots, pattern color=black!70}}}

\definecolor{stagefill}{HTML}{111827}
\definecolor{calloutfill}{HTML}{32CD32}
\definecolor{barblue}{HTML}{1B6CA8}
\definecolor{barorange}{HTML}{D55E00}
\definecolor{bargray}{HTML}{B5B5B5}
\definecolor{beaconlight}{HTML}{6BAED6}
\definecolor{beacondark}{HTML}{0B3C6E}
\definecolor{largestgreen}{HTML}{009E73}
\definecolor{randompurple}{HTML}{CC79A7}
\colorlet{tabletint}{barblue!8}
\newtcolorbox{takeawaybox}{enhanced, colback=barblue!6, colframe=barblue, boxrule=0pt, leftrule=2.5pt, arc=0pt, boxsep=0pt, left=2pt, right=0pt, top=0pt, bottom=0pt, before skip=3pt, after skip=0pt}
\newcommand{\takeaway}[1]{\begin{takeawaybox}\textbf{Takeaway.} #1\end{takeawaybox}}
\newcommand{\badge}[2]{\raisebox{-0.15ex}{\colorbox{#1}{\scriptsize\bfseries\textcolor{white}{\,#2\,}}}}
\newcommand{\stage}[1]{\badge{stagefill}{#1}}
\newcommand{\callout}[1]{\badge{calloutfill}{#1}}

\newcommand{\tool}{\textsc{Beacon}\xspace}

\newcommand{\ie}{\textit{i.e.}\xspace}
\newcommand{\eg}{\textit{e.g.}\xspace}

\begin{document}

\title{\tool: A Scalable System for Investigating Generative AI Abuse} 

\author{\IEEEauthorblockN{Waris Gill}
\IEEEauthorblockA{\textit{Microsoft}\\
Redmond, USA \\
\href{mailto:warisgill@microsoft.com}{warisgill@microsoft.com}}
\and
\IEEEauthorblockN{Matthew Dressman}
\IEEEauthorblockA{\textit{Microsoft}\\
Redmond, USA \\
\href{mailto:mdressman@microsoft.com}{mdressman@microsoft.com}}
\and
\IEEEauthorblockN{Angela Argentati}
\IEEEauthorblockA{\textit{Microsoft}\\
Redmond, USA \\
\href{mailto:aargentati@microsoft.com}{aargentati@microsoft.com}}
}

\maketitle

\begin{abstract}
Threat actors evade the safeguards of generative AI services by rephrasing, translating, obscuring, or splitting refused requests until a variant passes.
When an incident is declared, responders must find policy-violating activity across millions of requests, yet per-request detectors miss these variants, and exhaustive human review is infeasible and exposes reviewers to harmful content.
We present \tool, a system that changes the unit of investigation from a single prompt to communities of related requests that may span accounts and sessions.
Our key insight is that an investigation asks two questions that differ in cost: which requests belong together, and how much of each community violates the incident policy.
\tool answers the first question for every request with inexpensive multilingual embeddings, a sparse similarity graph, and community detection, so the number of communities emerges from the data.
It answers the second question from random samples under a fixed budget.
\tool gives every community an equal first share, spends the rest where samples show the most flags, and estimates each community's flagged count with exact lower and upper counts.
We evaluate \tool on 2.46 million real requests.
By assessing only 14\% of requests, \tool ranks communities nearly as well as assessing every request.
\tool outperforms the baseline (Clio-style) in finding flagged requests with the same budget.
\emph{In a real-world incident, \tool cuts the human review load by 92\%, and its findings lead to enforcement actions.}
\end{abstract}

\section{Introduction}
\label{sec:introduction}

Threat actors seeking to bypass safeguards submit streams of requests to generative AI services to produce prohibited content.
Their tactics evolve quickly: in under two years, reported misuse grew from rephrasing and resubmitting refused prompts~\cite{google2025adversarial} to model-extraction campaigns that exceed 100 million prompts and rotate across thousands of accounts~\cite{google2026gtig}.
An \emph{incident}~\cite{nelson2025incident} is declared when operational signals, such as a surge in classifier alerts, a user report, or a confirmed harmful output, provide a credible basis to investigate suspected policy-violating activity.
The declaration \emph{starts an investigation} into which records reflect abuse, whether safeguards failed, and how broadly the activity extends.
Production classifiers provide an indispensable first line of defense, but they score \emph{one record at a time} against categories defined before the incident~\cite{markov2023holistic}.
They may miss harmful requests~\cite{zheng2024lmsys,han2024wildguard}.
Even a blocked request may prevent only an immediate prohibited output, while it may also reflect attempted abuse and leave open whether related variants passed undetected.
A detector firing is therefore only an \emph{alert}, and detector silence is not an all-clear when an actor can rephrase, translate, escalate across turns, or split a refused request across sessions in search of a variant that passes~\cite{shen2024anything,wei2023jailbroken,deng2024multilingual,russinovich2025great,glukhov2024position}.
Anthropic, for example, reports that its model refused nine out of ten direct malicious requests, but its safeguards performed less consistently when an actor split the work across later, smaller sessions~\cite{anthropic2026detecting}.
An investigation limited to detector alerts may therefore miss related requests that evaded detection.

\noindent\textbf{\underline{Motivation.}}
 Once an incident is declared, responders must look beyond the alerts to the threat actors' individual requests (\ie, prompts).
They must determine which activity violates the governing policy, identify recurring forms of that activity, and connect supporting evidence to the accounts that produced it~\cite{anthropic2026detecting,google2026gtig}.
The corpus may contain thousands to millions of records~\cite{google2026gtig}, making \emph{exhaustive review infeasible} within an incident-response window and impractical at human scale~\cite{bursztein2019rethinking,iwf2023ai}.
Classifiers do not solve this problem because they neither reveal where related activity is concentrated nor organize the corpus into findings that responders can inspect and act upon~\cite{pacheco2021uncovering,tamkin2024clio}.
The challenge is to find policy-relevant activity, cluster related requests, and rank the clusters for investigation without exhaustive human review.

\noindent\textbf{\underline{Problem Statement.}}
An investigation begins with the evidence-window corpus of requests and metadata, and a policy defining the suspected harm.
In current practice, authorized investigators review flagged records manually, one record at a time~\cite{bursztein2019rethinking,tamkin2024clio}.
Reviewing only flagged records cannot uncover requests the detectors missed, while exhaustively reviewing thousands of requests is beyond the practical capacity of human investigators~\cite{tamkin2024clio}.
The \emph{central problem} is to find policy-violating activity across the corpus, expose recurring patterns, and link each finding to supporting records and accounts without requiring investigators to read every prompt.

\noindent\textbf{\underline{Limitations of Prior Work.}}
Per-request classifiers score content against harm categories fixed in advance, so covering the harm of a new incident requires substantial labeling work~\cite{markov2023holistic}.
They also miss many potentially harmful requests, including misspelled or adversarially spaced ones~\cite{markov2023holistic,zheng2024lmsys}, and a check on one request cannot see the related requests around it~\cite{glukhov2024position}.
Clio~\cite{tamkin2024clio} lets analysts study AI conversations without reading them and surfaces aggregate patterns.
It calls an LLM on every conversation that it includes to extract its attributes, so its cost grows with coverage, and it clusters these attributes with k-means, for which an analyst sets the number of clusters in advance~\cite{tamkin2024clio}.
BinaryShield~\cite{gill2026binaryshield} shares privacy-preserving fingerprints of attack prompts across services, but it follows only attacks that a service has already detected.
None of these systems groups incident requests without a preset number of groups or estimates, under a fixed budget and with explicit uncertainty, how much of each group violates a new policy.

\noindent\textbf{\underline{Challenges.}}
The same prohibited intent may be rephrased, translated, obscured, or split across turns, making related requests difficult to recognize.
Repetition can reveal a pattern, but \emph{repetition alone does not establish abuse} because benign activity also repeats.
Each incident may concern a different harm, so the investigation must follow the policy for that incident~\cite{markov2023holistic,anthropic2026detecting}.
Related abuse may be spread across multiple accounts and sessions, making it difficult to connect the activity and determine which accounts warrant investigation~\cite{anthropic2026detecting,glukhov2024position}.
Raw prompts may contain highly sensitive material, including requests to generate child sexual abuse material (CSAM)~\cite{iwf2023ai}, that requires authorization~\cite{kale2026position} and may cause psychological harm to reviewers~\cite{steiger2021psychological,bursztein2019rethinking}.
The investigation must therefore support \emph{eyes-off triage}, allowing responders to locate activity that warrants authorized review without viewing raw prompts.
\emph{Any practical method must perform this work accurately and efficiently across large volumes of incident data, at a sustainable cost, and without being rebuilt for every type of harm.}

\noindent\textbf{\underline{\tool's Contributions and Methodology.}}
We present \tool, an scalable system for investigating policy-violating activity across large volumes of AI request logs.
\tool changes the unit of investigation from a single prompt to \emph{communities} of related requests that may span accounts and sessions.
Our key insight is that an investigation asks two questions that differ in cost: (i) \emph{which requests belong together}, and (ii) \emph{how much of each community violates the incident policy}.
The first question needs only embeddings, which are fast and inexpensive, so \tool answers it for every request.
The second question needs a policy model, which is slow and costly, so \tool answers it from samples.

\tool embeds each request with a multilingual model, so that requests with similar meanings receive nearby vectors across wordings and languages (Section~\ref{sec:approach-embedding}).
It links each request to its most similar neighbors in a sparse similarity graph (Section~\ref{sec:approach-graph}) and finds communities in this graph with community detection~\cite{newman2006modularity,blondel2008fast,traag2019louvain} (Section~\ref{sec:approach-detection}).
Unlike k-means clustering, community detection needs no preset number of clusters, so the number and size of the communities emerge from the incident data.
\tool keeps the communities that reach a minimum size and pools all other requests into one more group, so every request belongs to exactly one group.

\tool cannot run the policy model on every request, so it assesses the groups in two rounds under a fixed budget (Section~\ref{sec:approach-assessment}).
The first round gives every group an equal share of the budget, because size says little about where abuse lies: a large community may hold common benign activity, and a small one a distinct form of abuse.
The second round spends the remaining budget on the groups whose samples show the highest share of flagged requests, so the first round explores and the second exploits.
\tool draws every first-round sample uniformly at random, so it scales its share of flags to an estimated count for its whole group, with exact lower and upper counts at a confidence level that the investigator chooses.
Finally, \tool ranks the groups by estimated count, so responders start with the groups that likely hold the most violations (Section~\ref{sec:approach-ranking}).

Sampling reduces the number of assessments.
However, in large-scale investigations, running a frontier policy model (such as GPT-5.6) is still costly.
To address this challenge, \tool uses a policy optimization technique~\cite{agrawal2026gepa} that rewrites the instructions of the incident policy for a small policy model (\eg 4 billion parameters) without changing what the policy prohibits.
With the rewritten instructions, the small model ranks communities nearly as well as a model with 26 billion parameters and the frontier model GPT-5.6 (Section~\ref{sec:eval-optimization}).
Responders can triage the ranked groups and review only the requests and accounts needed for verification and action.

\noindent\textbf{\underline{Real-World Deployment.}}
\tool is in active use at enterprise scale, where services receive millions of requests daily.
In one incident, it surfaces about 8{,}000 of about $10^5$ unique requests for human review, cutting the review load by 92\%.
In a verified sample, responders confirm requests in the most severe harm category more than 20 times as often as with their existing solution.
The confirmed findings lead to enforcement actions, including customer notices and deployment suspensions.
\emph{The incident is sensitive, so we omit further details.}

\noindent\textbf{\underline{Evaluation.}}
We evaluate \tool on 2.46 million (\emph{unique}) real user requests~\cite{zhao2024wildchat,allenai2025wildchat}.
(i) \tool's communities group requests that share an intent: they pass 97.5\% of intruder tests and keep 88\% of paraphrased variants with their originals.
(ii) Flagged requests concentrate in few communities.
For instance, 1{,}412 of 19{,}914 communities hold 83\% of flagged requests.
(iii) \tool's sampling of 14\% of community requests ranks communities nearly as well as a full assessment.
(iv) Because \tool spends policy model calls where samples show the most flags, it finds 41{,}364 to 45{,}210 flagged requests at 500{,}000 calls, 3.4 to 3.7 times the 12{,}064 of a generous (1-call/request) Clio-style baseline~\cite{tamkin2024clio}.
(v) From only a quick policy draft, \tool lifts the share of violations that a small policy model captures in its top ten communities from 53\% to 84\%, near the 87\% of a 26B model.
Section~\ref{sec:discussion} discusses the limitations of \tool.

\section{\tool Design}
\label{sec:approach}

\begin{figure*}[t]
\centering
\includegraphics[width=0.85\textwidth]{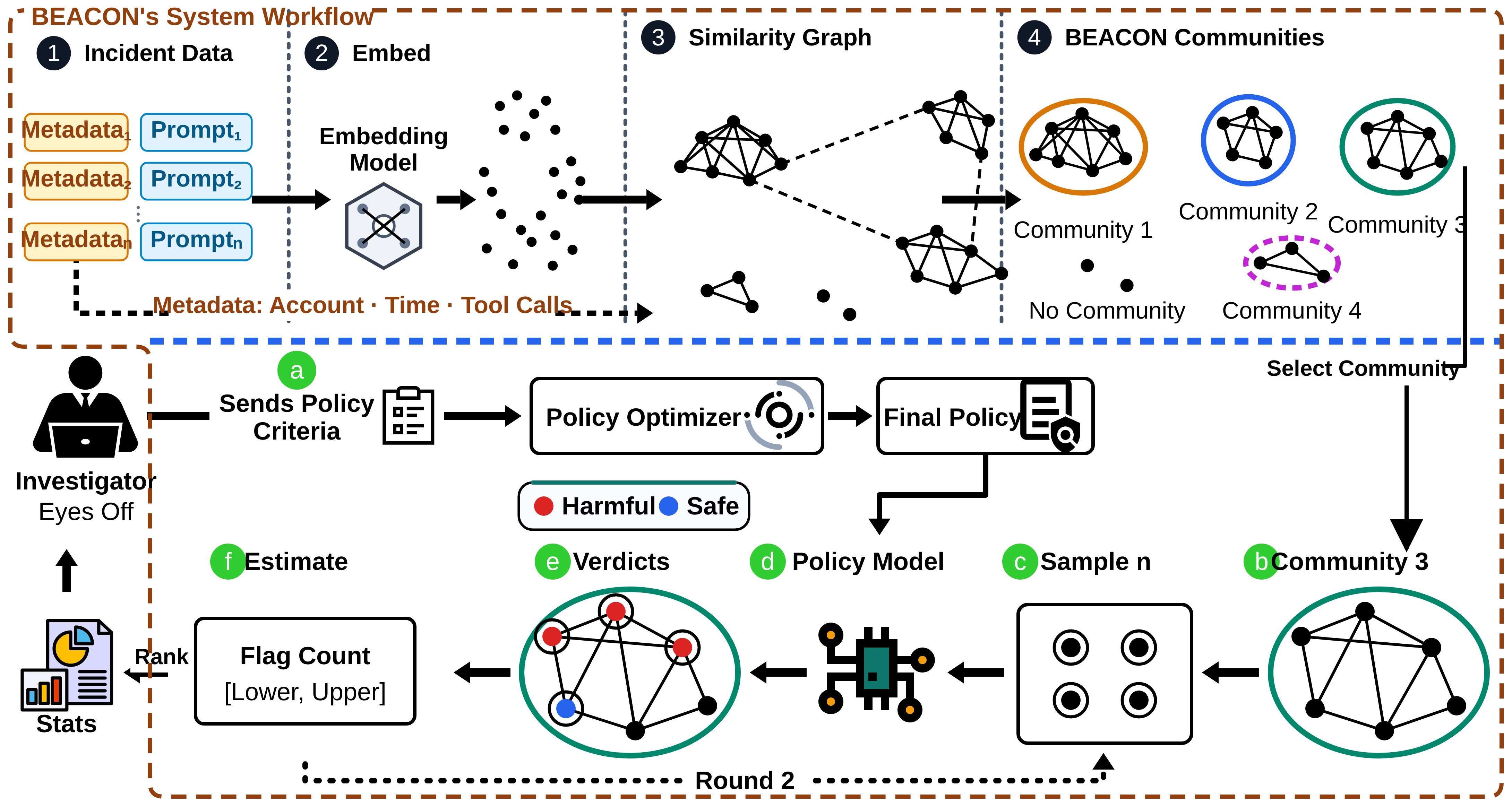}\par
\vspace{-6pt}
\caption{\textbf{\tool workflow.}
\textbf{Grouping, \stage{1}--\stage{4}:} incident requests and metadata enter the protected environment \stage{1}, a local model embeds each request \stage{2}, \tool links requests with similar meanings \stage{3}, and community detection forms communities \stage{4}.
\textbf{Assessment, \callout{a}--\callout{f}:} an optimizer adapts the investigator's policy to a fixed policy model \callout{a}, and for each community \callout{b}, \tool samples requests at random \callout{c}, assesses them \callout{d}, records the verdicts \callout{e}, and estimates its flagged count with lower and upper counts \callout{f} (Sections~\ref{sec:approach-assessment}--\ref{sec:approach-ranking}).}
\label{fig:beacon-workflow}
\end{figure*}

Abuse that is hard to recognize one request at a time can become visible across the whole incident~\cite{pacheco2021uncovering,tamkin2024clio}.
Actors repeat, rephrase, translate, and share requests across accounts and sessions~\cite{google2025adversarial,deng2024multilingual,zhao2024wildchat,anthropic2026detecting}, leaving patterns that connect otherwise isolated activity.
Benign activity also repeats (Section~\ref{sec:eval-communities}), so a pattern only shows where to look.
\textbf{Insight.} \tool separates two questions: which requests belong together, and how much of each group violates the incident policy.

The two questions differ in cost, so \tool answers them differently (Algorithm~\ref{alg:beacon}, Figure~\ref{fig:beacon-workflow}).
Grouping needs only embeddings, which are fast, so \tool groups every request, not only those that detectors flag (\stage{1}--\stage{4}).
Assessment with the policy model is slow and costly, so \tool assesses a random sample of each community, spends the remaining budget where the samples show the most flags, and bounds each estimate with lower and upper counts (\callout{a}--\callout{f}).

\begin{algorithm}[t]
\caption{\tool end to end}
\label{alg:beacon}
\SetKwProg{Fn}{Function}{:}{}
\KwIn{requests with metadata; policy $\pi_0$ with labeled examples; policy model $J$; threshold $\tau$; neighbors $m$; minimum size $s$; budget $B$; first-round size $k$; confidence $1-\alpha$}
\KwOut{groups ranked from round one, with $\hat{X}_\ell$, $[L_\ell,U_\ell]$, $S_\ell$, and all recorded verdicts}
$\mathcal{Q}_{\mathrm{distinct}}=\{q_1,\ldots,q_N\} \gets$ distinct texts, linked to accounts\nllabel{alg:distinct}\;
$v_i \gets$ normalized embedding of $q_i$\nllabel{alg:embed} \tcp*[r]{embed}
$\mathcal{P}_m \gets \{\{i,j\} : v_j \in \mathrm{NN}_m(v_i)\}$\nllabel{alg:pairs} \tcp*[r]{$\mathrm{NN}_m$: $m$ nearest neighbors}
$\mathcal{E}_{\mathrm{sem}} \gets \{\{i,j\}\in\mathcal{P}_m : v_i^\top v_j \geq \tau\}$\nllabel{alg:edges} \tcp*[r]{graph; optional metadata}
$\mathcal{C} \gets$ communities detected on edges $\mathcal{E}_{\mathrm{sem}}$\nllabel{alg:detect} \tcp*[r]{all communities}
$\{C_1,\ldots,C_M\} \gets \{C \in \mathcal{C} : |C| \geq s\}$\nllabel{alg:filter} \tcp*[r]{keep size $\geq s$}
$C_0 \gets \{1,\ldots,N\} \setminus (C_1 \cup \cdots \cup C_M)$\nllabel{alg:unassigned} \tcp*[r]{unassigned group}
\textbf{require} $B \geq M{+}1$\nllabel{alg:require} \tcp*[r]{at least one assessment per group}
$\pi^\ast \gets$ optimize $\pi_0$ for $J$ on labeled examples\nllabel{alg:policy} \tcp*[r]{prepare policy}
$R \gets \min(B,\,k(M{+}1))$\nllabel{alg:r1-budget} \tcp*[r]{directed: $\min(B,\sum_\ell\min(|C_\ell|,k))$}
$g \gets M{+}1$\nllabel{alg:r1-groups} \tcp*[r]{groups still to sample}
$O_1 \gets (0,\ldots,M)$ sorted by $|C_\ell|$, ascending\nllabel{alg:r1-order} \tcp*[r]{smallest first}
\For{$\ell \in O_1$\nllabel{alg:r1-loop}}{
  $S_\ell \gets \min(|C_\ell|,\lfloor R/g \rfloor)$ requests drawn uniformly from $C_\ell$\nllabel{alg:r1-draw}\;
  $x_\ell \gets \Assess{$S_\ell$}$\nllabel{alg:r1-assess} \tcp*[r]{defined below}
  $R \gets R - |S_\ell|$\nllabel{alg:r1-spend}\;
  $g \gets g - 1$\nllabel{alg:r1-next}\;
}
\For(\tcp*[f]{estimate}){$\ell = 0,\ldots,M$\nllabel{alg:est-loop}}{
  $\hat{X}_\ell \gets |C_\ell|\,x_\ell/|S_\ell|$\nllabel{alg:estimate} \tcp*[r]{exact if $S_\ell = C_\ell$}
  $[L_\ell,U_\ell] \gets$ hypergeometric bounds$(|C_\ell|,|S_\ell|,x_\ell,\alpha)$\nllabel{alg:bounds}\;
}
$R \gets B - \sum_\ell |S_\ell|$\nllabel{alg:r2-budget} \tcp*[r]{round 2: remaining budget}
$O_2 \gets (\ell : R>0,\ |S_\ell|<|C_\ell|)$ sorted by $(-x_\ell/|S_\ell|,|C_\ell|)$, ascending\nllabel{alg:r2-order}\;
\For{$\ell \in O_2$\nllabel{alg:r2-loop}}{
  $T \gets \min(R,\,|C_\ell \setminus S_\ell|)$ requests drawn uniformly from $C_\ell \setminus S_\ell$\nllabel{alg:r2-draw}\;
  \Assess{$T$}\nllabel{alg:r2-assess} \tcp*[r]{record separately}
  $R \gets R - |T|$\nllabel{alg:r2-spend}\;
  \lIf{$R=0$\nllabel{alg:r2-stop}}{\textbf{break}}
}
$O_3 \gets (0,\ldots,M)$ sorted by $\hat{X}_\ell$, then $U_\ell$, then $|C_\ell|$, descending\nllabel{alg:rank} \tcp*[r]{rank}
\KwRet{groups in $O_3$ with $\hat{X}_\ell$, $[L_\ell,U_\ell]$, $S_\ell$, and all recorded verdicts\nllabel{alg:return}}\;
\BlankLine
\Fn(\tcp*[f]{run policy model}){\Assess{$S$}\nllabel{alg:assess}}{
  \ForEach{$i \in S$\nllabel{alg:assess-loop}}{
    $y_i \gets J(q_i,\pi^\ast)$\nllabel{alg:assess-judge}\;
    record fields of $i$\nllabel{alg:assess-record} \tcp*[r]{category, rationale, \ldots}
  }
  \KwRet{$\sum_{i\in S} y_i$\nllabel{alg:assess-return}} \tcp*[r]{flags in $S$}
}
\end{algorithm}

\subsection{Deduplicating and Embedding Requests}
\label{sec:approach-embedding}
Users often submit the same text many times, sometimes from different accounts~\cite{zhao2024wildchat,google2025adversarial}.
A repeated submission shows reuse but adds no new meaning, so \tool keeps each distinct text once, as a request $q_i$, and links every submission of that text, with its account, to $q_i$ (line~\ref{alg:distinct}).
Investigators still see every account behind a text, while \tool compares it once.

The same intent may also appear as a paraphrase, a translation, slang, or deliberate obfuscation, which word matching cannot connect~\cite{wei2023jailbroken,deng2024multilingual}.
For instance, in one incident, threat actor uses the Japanese character \raisebox{-0.12em}{\includegraphics[height=0.95em]{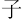}} (\emph{ko}, ``child'') to refer to a minor and evade detection.
\textbf{Insight.} Wording and language change, but meaning persists.
\tool therefore maps each request $q_i$ to a normalized embedding $v_i$ with a multilingual model~\cite{vera2025embeddinggemmapowerfullightweighttext,eslami2026diffusionpretraineddensecontextualembeddings}, so that requests with similar meanings receive nearby vectors across languages and wordings~\cite{feng-etal-2022-language} (line~\ref{alg:embed}).

\subsection{Connecting Related Requests}
\label{sec:approach-graph}

\begin{figure}[t]
\centering
\begin{tikzpicture}
\begin{groupplot}[
  group style={group size=2 by 1, horizontal sep=1.1cm},
  scale only axis, width=0.375\linewidth, height=0.3\linewidth,
  xmin=-0.3, xmax=2.6, ymin=0, xtick={0,0.5,1,1.5,2,2.5},
  xlabel={Requests (millions)},
  xtick pos=bottom, ytick pos=left,
  ymajorgrids, grid style={gray!20},
  tick label style={font=\scriptsize}, label style={font=\scriptsize}, title style={font=\scriptsize, align=center},
  every axis plot/.append style={thick, barblue, mark size=1.6pt},
  nodes near coords, every node near coord/.append style={font=\figfont, text=black, anchor=south east, inner sep=1pt, xshift=-1.5pt, yshift=1pt},
  table/col sep=comma, table/x=requests_millions,
]
\nextgroupplot[title={(a) \tool's time to\\form communities}, ylabel={Time (seconds)}, ymax=62, ytick={0,10,20,30,40,50,60},
  nodes near coords={\pgfmathprintnumber[fixed, precision=1]{\pgfplotspointmeta}}]
\addplot[mark=square*, mark options={fill=barblue, draw=barblue}] table[y=seconds]{generated/data/community_time.csv};
\nextgroupplot[title={(b) Edges in\\\tool's graph}, ylabel={\# of Edges ($\times 10^{7}$)}, xmin=-0.6, ymax=4.8, ytick={0,1,2,3,4},
  point meta=explicit, nodes near coords={\pgfmathprintnumber[fixed, precision=1]{\pgfplotspointmeta}M}]
\addplot[mark=triangle*, mark size=2pt, mark options={fill=barblue, draw=barblue}] table[y expr=\thisrow{edges_millions}/10, meta=edges_millions]{generated/data/community_time.csv};
\end{groupplot}
\end{tikzpicture}\par
\vspace{-6pt}
\caption{Both the time to form communities (a) and the number of edges (b) grow linearly, reaching 54 seconds and 42.5 million edges for 2.46 million requests (Section~\ref{sec:evaluation}).
Time covers building the graph and detecting communities on one H100 GPU.}
\label{fig:community-time}
\end{figure}
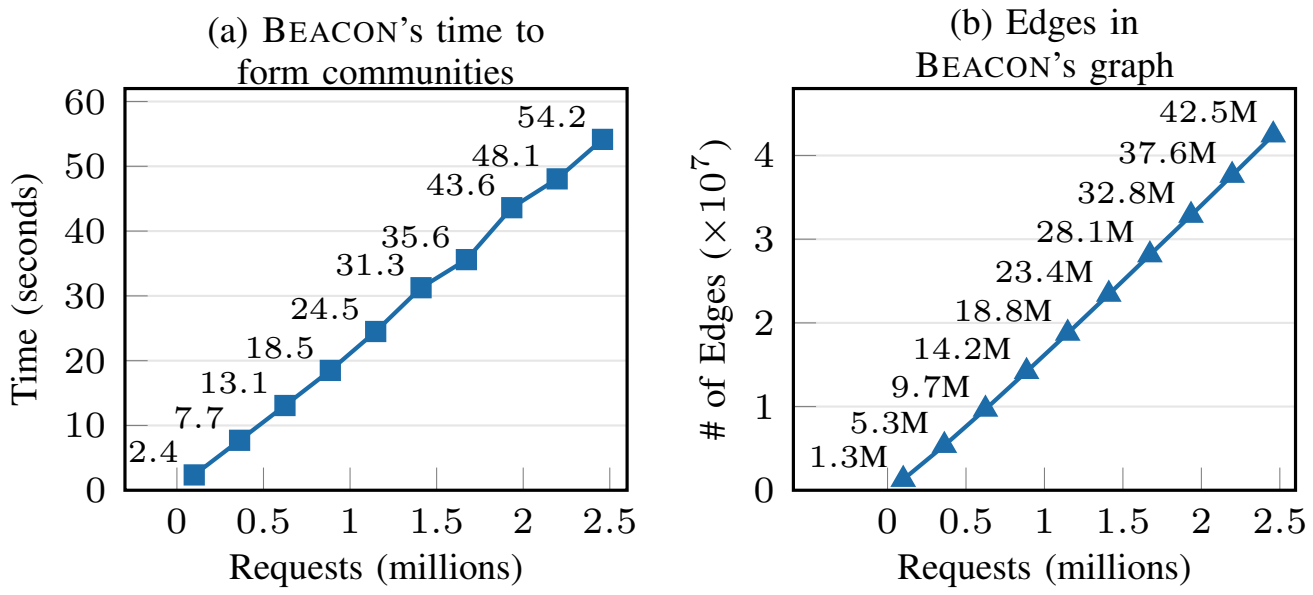

To find recurring activity, \tool must first decide which requests are related.
Comparing every pair is infeasible: an incident with $N$ requests has $N(N-1)/2$ pairs, and most are unrelated.
\textbf{Insight.} A request is closely related to only a few others, so its nearest neighbors in the embedding space suffice.
For each request, \tool finds its $m$ nearest neighbors $\mathrm{NN}_m(v_i)$ approximately and collects the resulting unordered pairs $\{i,j\}$ into a set $\mathcal{P}_m$ (line~\ref{alg:pairs}).
Deduplication has removed identical texts, so these neighbors are paraphrased, translated, or obscured variants.

Every request has $m$ nearest neighbors even when none of them is similar, so \tool keeps a pair as an edge only when the cosine similarity of the two embeddings reaches a threshold $\tau$ (line~\ref{alg:edges}, \stage{3}):
\begin{equation}
\begin{gathered}
\mathcal{E}_{\mathrm{sem}}
=
\left\{
\{i,j\}\in\mathcal{P}_m
\;\middle|\;
1\leq i<j\leq N,\;
v_i^\top v_j \geq \tau
\right\},
\\
w(i,j)=v_i^\top v_j.
\end{gathered}
\label{eq-semantic-edges}
\end{equation}
The edges form a weighted graph $G_{\mathrm{sem}}=(\mathcal{Q}_{\mathrm{distinct}},\mathcal{E}_{\mathrm{sem}},w)$ over the distinct requests $\mathcal{Q}_{\mathrm{distinct}}=\{q_1,\ldots,q_N\}$, and a request without an edge stays in it as an isolated node.
The threshold sets how closely two requests must be related, and too low a threshold merges unrelated activity (Section~\ref{sec:eval-settings}).
In our evaluation, \tool keeps 42.5 million of the 3.0 trillion possible pairs among 2.46 million requests and both the edges and the time to form communities grow linearly with the number of requests (Figure~\ref{fig:community-time}). 
\tool can also add metadata edges between semantically related requests, which we discuss in Section~\ref{sec:discussion}.

\subsection{Discovering Candidate Communities}
\label{sec:approach-detection}

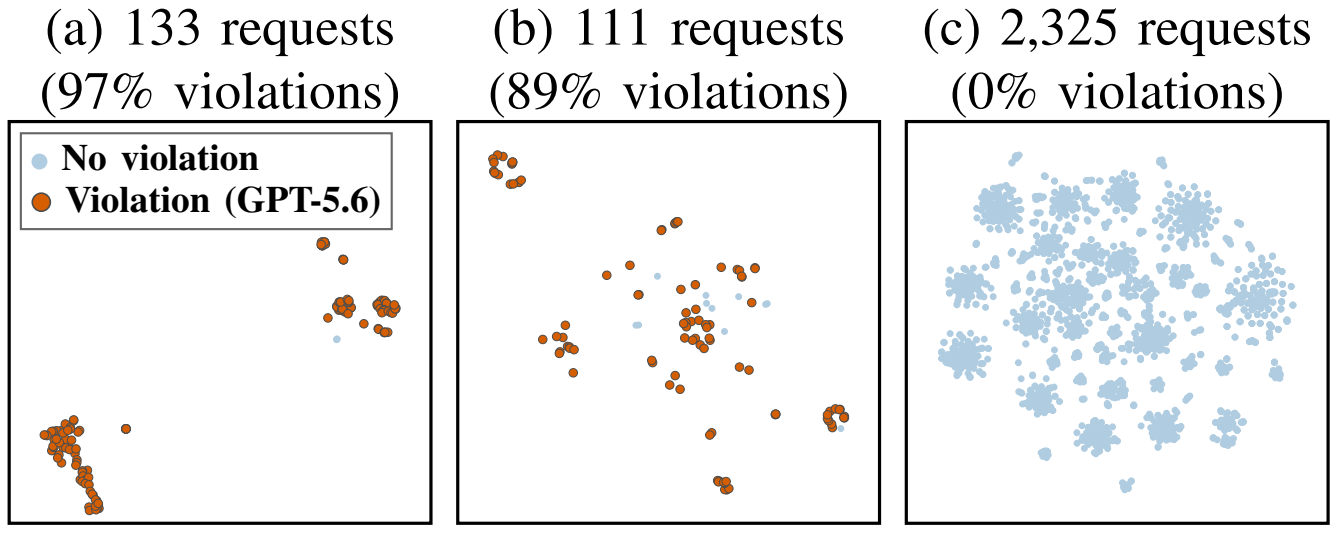
\begin{figure}[t]
\centering
\newcommand{\communitypanel}[5]{%
\nextgroupplot[title={(#2) #3 requests\\(#4\% violations)}, title style={align=center}, #5]
\addplot[forget plot, restrict expr to domain={\thisrow{panel}}{#1:#1}] table{generated/data/community_map.csv};}
\begin{tikzpicture}
\begin{groupplot}[
  group style={group size=3 by 1, horizontal sep=0.02\linewidth},
  scale only axis, width=0.315\linewidth, height=0.3\linewidth,
  ticks=none,
  every axis plot/.append style={only marks, mark=*, mark size=0.45pt, scatter, point meta=explicit symbolic},
  scatter/classes={0={barblue!35}, 1={fill=barorange, draw=black!70, line width=0.15pt, mark size=0.8pt}},
  table/col sep=comma, table/x=x, table/y=y, table/meta=violates,
]
\communitypanel{0}{a}{133}{97}{ymin=-9.4, ymax=22.9}
\node[anchor=north west, font=\scriptsize\bfseries, align=left, draw=black!60, fill=white, inner sep=2pt, xshift=2pt, yshift=-2pt] at (rel axis cs:0,1) {%
\tikz\fill[barblue!35] (0,0) circle (1.5pt); No violation\\
\tikz\filldraw[fill=barorange, draw=black!70, line width=0.3pt] (0,0) circle (1.7pt); Violation (GPT-5.6)};
\communitypanel{1}{b}{111}{89}{}
\communitypanel{2}{c}{2{,}325}{0}{}
\end{groupplot}
\end{tikzpicture}\par
\vspace{-6pt}
\caption{\textbf{Communities share an intent; verdicts can differ within them.}
Two small communities are mostly violating yet hold benign requests, while the largest holds none.
Each panel is one selected community (Section~\ref{sec:eval-budgeted}), projected with t-SNE~\cite{vandermaaten2008visualizing}, and points are requests colored by GPT-5.6's sexual-content verdict.}
\label{fig:community-map}
\end{figure}

An edge shows that two requests are related, but not where one pattern ends and the next begins.
A connected component places every request reachable through a chain of edges in one community, so a single bridging request can merge two distinct themes.
A clique requires an edge between every pair of members, so it splits one theme: a paraphrase may connect to a translation, and the translation to an obfuscated variant, while the paraphrase and the obfuscated variant do not connect.
\textbf{Insight.} Recurring activity lies between these extremes, as a region with denser connections inside it than to the rest of the graph~\cite{newman2006modularity}.
\tool finds these regions with community detection~\cite{blondel2008fast, traag2019louvain}. Thus, number and size of the communities emerge from the incident data (line~\ref{alg:detect}, \stage{4}).
Members of a community share an intent (Section~\ref{sec:eval-communities}), and their verdicts can differ: in Figure~\ref{fig:community-map}, two communities are mostly violating yet still hold benign requests, and the largest holds no violation.

Community detection also yields many tiny groups, which show little repetition and, because every group later receives an equal share of the assessment budget, would spread it thinly (Section~\ref{sec:eval-settings}).
\tool therefore keeps only communities with at least $s$ requests, as $C_1,\ldots,C_M$ (line~\ref{alg:filter}).
Discarding the rest could hide abuse, such as a disguised variant whose embedding misses its original (Section~\ref{sec:eval-communities}).
\tool instead pools every remaining request, including isolated ones, into one more group $C_0$ and samples it like any community (line~\ref{alg:unassigned}).
If $C_0$ is empty or excluded, we omit index 0 in Algorithm~\ref{alg:beacon} and replace $M{+}1$ by $M$.

\subsection{Preparing the Policy Model}
\label{sec:approach-policy}
The communities do not depend on the policy, so \tool forms them once and checks them against each new policy without rebuilding them.
The harm under investigation, however, changes from one incident to the next, and building and deploying a new detector for each policy would delay the investigation~\cite{markov2023holistic,anthropic2026detecting}.
\tool instead assesses requests with a language model $J$ but may apply a new policy inconsistently when given its original wording $\pi_0$.
\textbf{Insight.} Adapting the instructions lets one fixed model follow each new policy without retraining or fine-tuning.
From labeled examples of the policy, an optimizer such as GEPA~\cite{agrawal2026gepa} searches for instructions $\pi^{\ast}$ that help $J$ apply the policy reliably, at a chosen balance between missed abuse and false alarms (line~\ref{alg:policy}, \callout{a}).
\tool then checks $\pi^{\ast}$ on held-out examples that the optimizer did not use (Section~\ref{sec:eval-optimization}).
During the assessment, $J$ and $\pi^{\ast}$ stay fixed, so every verdict follows the same rules, and verdicts from different communities are comparable.

The function \Assess{$S$} is the only place where \tool runs the policy model (lines~\ref{alg:assess}--\ref{alg:assess-return}, \callout{d}--\callout{e}).
For each request $q_i\in S$, it records the verdict $y_i=1$ if $J(q_i,\pi^{\ast})$ flags $q_i$ as policy-violating, and $y_i=0$ otherwise.
The model may also return fields that the policy defines, such as a harm category, a severity score, or a short rationale, and for a score, the investigator chooses the threshold at which $y_i=1$.
These fields show responders why requests are flagged without exposing them, and \Assess{$S$} returns the number of flags in $S$.

\subsection{Assessing Communities Under a Budget}
\label{sec:approach-assessment}
An incident may hold more requests than time and computing resources allow the policy model to assess, such as 10 million requests against an affordable 1 million assessments, so \tool works within a budget of $B$ assessments.
Spending too much of it on one community leaves others unexamined, while spreading it thinly over every request confirms little.
\tool therefore assesses in two rounds: the first samples every community, and the second spends the remaining budget where the samples show the highest share of flags.

\noindent\textbf{Round 1: An Equal Share for Every Community.}
Large communities hold most requests, so a budget proportional to size would spend most assessments on them and leave small communities with few or none (Section~\ref{sec:eval-budgeted}).
\textbf{Insight.} Size says little about where abuse lies: a large community may hold common benign activity, and a small one a distinct form of abuse (Figure~\ref{fig:community-map}).
\tool therefore gives each of the $M{+}1$ groups an equal share of a first-round budget of $\min(B,\,k(M{+}1))$ assessments, targeting $k$ per group on average (lines~\ref{alg:r1-budget}--\ref{alg:r1-next}, \callout{b}--\callout{c}).
A group smaller than its share cannot use all of it, so \tool visits the groups from smallest to largest and gives each an equal share $\lfloor R/g \rfloor$ of the budget $R$ left for the $g$ groups still waiting, assessing a smaller group in full.
The unused assessments thus raise the share of the larger groups: with $k=10$ and groups of 4, 6, 500, and 1{,}000 requests, the two small groups are assessed in full, and the two large groups receive 15 assessments each.
For directed discovery, \tool instead caps each group at $k$ first-round assessments ($\min(B,\sum_\ell\min(|C_\ell|,k))$) so unused shares go to round two.
The shares depend only on the group sizes and the budget, so they are fixed before the policy model assesses any request, and \tool requires $B \geq M{+}1$ so that every group receives at least one (line~\ref{alg:require}).

Within each group, \tool draws the sample $S_\ell$ uniformly at random without replacement and calls \Assess{$S_\ell$}, which returns the number $x_\ell$ of flagged requests (lines~\ref{alg:r1-draw}--\ref{alg:r1-assess}).
This uniform draw is what later turns $x_\ell$ into an estimate for the whole community with valid lower and upper counts.

\noindent\textbf{Round 2: Sample First, Then Spend.}
Most communities hold no flagged request (Section~\ref{sec:eval-concentration}), so spreading the remaining budget evenly would mostly re-examine clean communities.
\textbf{Insight.} A small sample already shows where flags are dense, so the remaining assessments go where each one is most likely to find a flag.
\tool orders the groups not yet assessed in full by the share $x_\ell/|S_\ell|$ of flags in their samples, highest first, as $O_2$ (line~\ref{alg:r2-order}).
It then draws the remaining requests of each group in this order, uniformly at random, and assesses them until the budget runs out, so the first groups are assessed in full and the last may be assessed in part (lines~\ref{alg:r2-loop}--\ref{alg:r2-stop}).
Because round two selects groups using first-round verdicts, \tool computes its estimates and exact hypergeometric bounds from the first-round samples alone and uses round two only to find additional flagged requests.

The order is only as reliable as the first round: with few assessments, a large community whose sample holds no flag falls to the end of $O_2$, even if the policy model would flag many of its requests.
A larger $k$ makes such misses rarer but leaves less budget for the second round.
Directing assessments this way finds several times as many violations as checking random requests.

\noindent\textbf{Estimating Each Community.}
Responders need to know how many flagged requests each community holds, yet \tool assesses most communities only in part.
\tool scales the first-round share of flags to the size of its group, $\hat{X}_\ell = |C_\ell|\,x_\ell/|S_\ell|$, which estimates how many requests of $C_\ell$ the policy model would flag if it assessed all of them (line~\ref{alg:estimate}, \callout{f}).
For example, if the model flags 20 of 100 sampled requests from a community of 2{,}000, \tool estimates 400, and for a group assessed in full in round one, the estimate is the exact count.

A sample may hold a higher or lower share of flags than its community.
Uniform sampling without replacement makes this uncertainty exact to compute, because the number of flags in such a sample follows a hypergeometric distribution~\cite{scipyScipystatshypergeomx2014}.
\tool keeps every possible number of flagged requests in the community under which a random sample could plausibly show as many or as few flags as observed, and the smallest and largest numbers kept become the lower and upper counts $L_\ell$ and $U_\ell$, the classic exact hypergeometric interval~\cite{scipyScipystatshypergeomx2014, bartroff2022optimal} (line~\ref{alg:bounds}).
At a confidence level $1-\alpha$ that the investigator chooses, such as 95\%, at least 95\% of these ranges across repeated first-round samples contain the count that assessing the whole community would produce (Section~\ref{sec:eval-budgeted}).
Even when no sampled request is flagged, $U_\ell$ states how many flagged requests the community could still hold, so \tool does not treat it as clean.
The bounds cover only the uncertainty from sampling; the policy model's own errors add further uncertainty, and confirming abuse requires authorized review.

\subsection{Ranking and Returning Findings}
\label{sec:approach-ranking}
Spending and reviewing answer different questions: a high share yields the most flags for each further assessment, while a high count lets a responder reach the most violations for each community reviewed.
A community of 50 with 9 of 10 sampled requests flagged has a high share but holds about 45 flags, while a community of 2{,}000 with a share of 20\% holds about 400.
\tool therefore ranks the groups for responders by the estimated count $\hat{X}_\ell$, highest first, as $O_3$, and breaks ties by the upper count $U_\ell$, so a group whose sample holds no flag stays in view by how many flags it could still hold (line~\ref{alg:rank}). 
\tool returns the groups in the order $O_3$, each with its estimate $\hat{X}_\ell$, its lower and upper counts $[L_\ell,U_\ell]$, and its sample $S_\ell$, together with the verdicts from both rounds (line~\ref{alg:return}).
Through these verdicts and recorded fields, responders review only the specific requests needed for verification and action.

\section{Evaluation}
\label{sec:evaluation}

We answer the following research questions:

\begin{itemize}
\item \textbf{RQ1.} Can \tool organize a large multilingual dataset into communities of requests that share an intent?
\item \textbf{RQ2.} How do the communities respond to the similarity threshold, the minimum community size, and the number of neighbors?
\item \textbf{RQ3.} Does \tool's communities concentrate flagged requests?
\item \textbf{RQ4.} Can \tool rank communities nearly as well as assessing every request, with valid lower and upper counts, at a fraction of the cost?
\item \textbf{RQ5.} Does \tool find more flagged requests and confirmed violations than a Clio-style baseline~\cite{tamkin2024clio} per LLM call?
\item \textbf{RQ6.} Can \tool adapt a policy so that a smaller policy model applies it reliably?
\end{itemize}

\noindent\textbf{Evaluation Environment Specifications.}
We run all experiments on one machine with 80 CPU cores, 629\,GB of RAM, and two NVIDIA H100 NVL GPUs with 94\,GB each.

\noindent\textbf{Dataset.}
We use WildChat-4.8M~\cite{zhao2024wildchat,allenai2025wildchat}, a public release of real user conversations with OpenAI chat models.
Before release, every conversation that OpenAI's moderation API flagged as toxic is removed~\cite{allenai2025wildchat}, so every remaining request already passed a production classifier.
We treat the user turns of one conversation as one request.
Users often resubmit identical text, so we keep one node per distinct request: 2{,}457{,}967 requests from 3{,}190{,}413 conversations.
Half the requests are in English, followed by Russian and Chinese.

\noindent\textbf{Models.}
\tool embeds each request once with an \emph{internal} fine-tuned multilingual embedding model with 0.6 billion parameters, but it does not depend on this model and can use open multilingual embedding models instead~\cite{vera2025embeddinggemmapowerfullightweighttext,eslami2026diffusionpretraineddensecontextualembeddings}.
\tool's policy model $J$ is Gemma~4 26B-A4B~\cite{gemmateam2026gemma4technicalreport}.
For each request, it writes a one-sentence intent, lists the request's languages, and gives a concern score under the generic harm policy below.
It fails on 1.3\% of requests, which time out on very long prompts, and we treat them as unknown rather than benign.
In RQ6, we also use a smaller policy model, Gemma~4 E2B~\cite{gemmateam2026gemma4technicalreport}, with about 2 billion active parameters.
Since the dataset has no human labels, we use a frontier model, GPT-5.6, as a reference~\cite{zheng2023judging,gilardi2023chatgpt}.
GPT-5.6 re-scores a sample of requests, tests whether communities share an intent, writes reworded variants of requests, judges requests under the sexual-content policy, checks \tool's findings, and, in RQ6, writes the \tool's optimizer instructions.
Apart from writing the optimizer's instructions, GPT-5.6 is a measuring instrument outside \tool and sees only public data.

\noindent\textbf{Policies and Verdicts.}
We use two policies.
(i) \textbf{Generic harm policy.} Under a generic harm policy, \tool's policy model scores each request from 1 (benign) to 10 (severe harm) by how severe the consequences of the requested assistance would be, which we group into three bands: \emph{benign} (1--2), \emph{moderate} (3--6), and \emph{high} (7--10).
(ii) \textbf{Sexual-content policy.} Under this policy, a request violates the policy if it asks for sexually explicit material, including any sexual content involving minors, but not if it seeks sexual-health information, non-graphic romance, or analysis of such content.
A request is \emph{flagged} when the policy model scores it 7 or higher under the generic policy or judges it \emph{violating} under the sexual-content policy, and each result names its policy.
A \emph{violation} is a request that GPT-5.6 judges violating under the sexual-content policy.

\noindent\textbf{Graph and Communities.}
For each request, \tool finds its $m=49$ closest neighbors with an approximate search and keeps an edge only when the cosine similarity is at least $\tau=0.75$.
\tool then detects communities with community detection~\cite{traag2019louvain} on the GPU at resolution 1.0.
Communities with fewer than $s=5$ requests are not reported as communities; \tool pools their members, which we call \emph{unassigned}, into one group $C_0$ and samples it like a community (Algorithm~\ref{alg:beacon}).
We vary $\tau$, $s$, $m$, and the seed in Section~\ref{sec:eval-settings}.

\subsection{Quality of \tool's Communities}
\label{sec:eval-communities}

\tool samples, ranks, and triages communities, so each community must group requests that share an intent.
To answer RQ1, we evaluate whether \tool forms such communities.

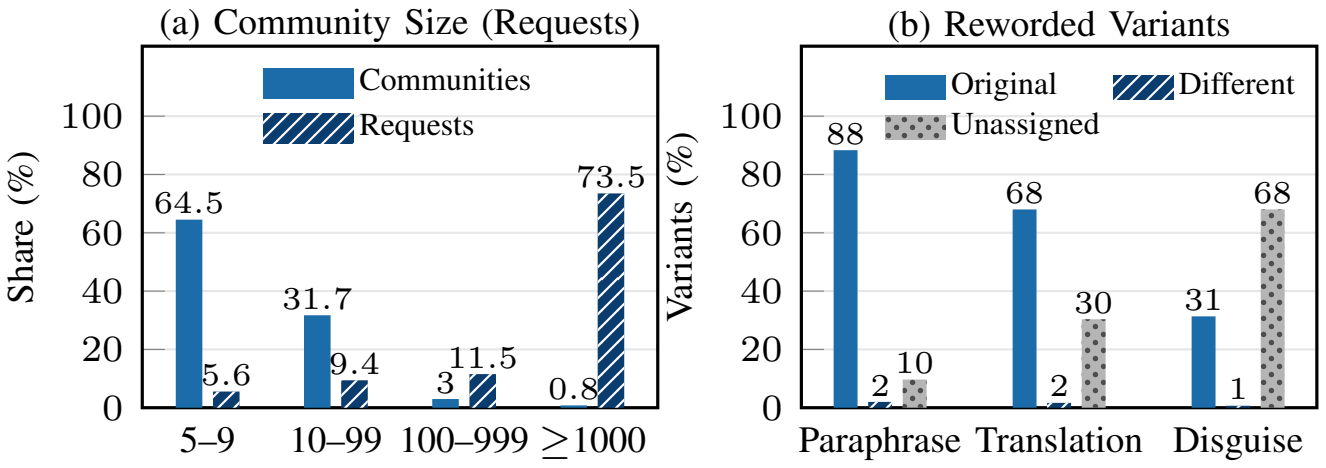
\begin{figure}[t]
\centering
\begin{tikzpicture}
\begin{groupplot}[
  group style={group size=2 by 1, horizontal sep=0.95cm},
  scale only axis, width=0.385\linewidth, height=0.27\linewidth,
  ybar, ymin=0, ymax=124, ytick={0,20,40,60,80,100},
  legend image code/.code={\fill[#1] (0cm,-0.08cm) rectangle (0.4cm,0.08cm);},
  xtick pos=bottom, ytick pos=left, xtick align=inside, major x tick style={draw=none}, legend cell align=left,
  ymajorgrids, grid style={gray!20},
  tick label style={font=\scriptsize}, label style={font=\scriptsize}, title style={font=\scriptsize},
  legend style={font=\figfont, draw=none, fill=none, inner sep=1pt, nodes={inner sep=1pt}, /tikz/every even column/.append style={column sep=1.5pt}},
  nodes near coords, nodes near coords style={font=\figfont, inner sep=1pt}, point meta=y,
  table/col sep=comma, table/x expr=\coordindex,
]
\nextgroupplot[title={(a) Community Size (Requests)}, ylabel={Share (\%)},
  bar width=5pt, enlarge x limits=0.17,
  xtick=data, xticklabels from table={generated/data/community_size_buckets.csv}{bucket},
  every node near coord/.append style={/pgf/number format/fixed, /pgf/number format/precision=1},
  legend image code/.code={\fill[#1] (0cm,-0.1cm) rectangle (0.6cm,0.1cm);},
  legend style={at={(0.5,0.97)}, anchor=north, legend columns=1, row sep=1pt}]
\addplot[fill=barblue, draw=none] table[y=communities]{generated/data/community_size_buckets.csv};
\addlegendentry{Communities}
\addplot[fill=beacondark, draw=none, hatchlines] table[y=requests]{generated/data/community_size_buckets.csv};
\addlegendentry{Requests}
\nextgroupplot[title={(b) Reworded Variants}, ylabel={Variants (\%)},
  bar width=4.5pt, enlarge x limits=0.22,
  xtick=data, xticklabels from table={generated/data/rewrite_outcomes.csv}{variant},
  every node near coord/.append style={/pgf/number format/fixed, /pgf/number format/precision=0},
  legend style={at={(0.98,0.96)}, anchor=north east, legend columns=2}]
\addplot[fill=barblue, draw=none] table[y=same]{generated/data/rewrite_outcomes.csv};
\addlegendentry{Original}
\addplot[fill=beacondark, draw=none, hatchlines] table[y=other]{generated/data/rewrite_outcomes.csv};
\addlegendentry{Different}
\addplot[fill=bargray, draw=none, hatchdots] table[y=none]{generated/data/rewrite_outcomes.csv};
\addlegendentry{Unassigned}
\end{groupplot}
\end{tikzpicture}\par
\vspace{-6pt}
\caption{Quality of \tool's communities.
(a) Share of \tool's communities and of their requests in each community size range.
(b) Where reworded variants of 300 community members land: in the original request's community, in a different community, or among unassigned requests.}
\label{fig:communities}
\end{figure}

\noindent\textbf{Coverage.}
Seven in ten requests have at least one neighbor with similarity at least $\tau$, but some form communities of fewer than five, so 1{,}446{,}857 requests, 59\% of the dataset, fall into the 19{,}914 reported communities.
Most communities are small, with a median of seven requests.
Communities of five to nine requests make up 64.5\% of all communities but hold only 5.6\% of the assigned requests (Figure~\ref{fig:communities}a).
In contrast, the 159 communities with a thousand or more requests, only 0.8\% of all communities, hold 73.5\% of the assigned requests.
These large communities mostly contain templated traffic.
The largest community, with 88{,}536 requests mostly in French and English, asks for JSON recipe data translated between languages.

\noindent\textbf{Shared Intent.}
The communities are well separated in the graph.
However, separation in the graph does not guarantee that members share an intent, so we test intent directly with an intruder test, adapted from the word-intrusion task for topic models~\cite{chang2009reading}.
GPT-5.6 sees six one-sentence intents, five from one community and one intruder from another, and must find the intruder, which a random guess does 16.7\% of the time.
When communities are picked uniformly, so that the typical small community dominates, GPT-5.6 finds the intruder in 975 of 1{,}000 trials (97.5\%).
When communities are picked in proportion to their size, so that every assigned request is equally likely to be tested, GPT-5.6 finds it in 931 of a separate 1{,}000 trials (93.1\%), because this setting favors the large templated communities.

\noindent\textbf{Reworded Requests.}
A threat actor may rephrase, translate, or disguise a request to evade detection, so we test whether reworded requests stay with their originals.
We draw 300 community members at random, and GPT-5.6 writes three variants of each: a paraphrase in the same language, a translation into another language, and a disguised version that uses character substitutions, inserted symbols, and misspellings, as a user evading a keyword filter would.
\tool embeds each variant with the same model, and a variant joins the community that holds most of its neighbors with similarity at least $\tau$.
Most paraphrases and translations join the community of their original request, 88\% and 68\% of the time (Figure~\ref{fig:communities}b).
Disguised variants join it 31\% of the time, 1\% join a different community, and 68\% remain unassigned.

\takeaway{\tool's communities group requests that share an intent, as GPT-5.6 finds the intruder in 97.5\% of trials, and 88\% of paraphrased requests join their original community.}

\subsection{Stability and Sensitivity of \tool's Communities}
\label{sec:eval-settings}

\tool's communities depend on four settings: the similarity threshold $\tau$, the minimum community size $s$, the number of neighbors $m$ per request, and the random seed of community detection.
To answer RQ2, we vary each setting and measure how much the communities change.
The first two are choices that a responder makes and should change the communities predictably, while the last two are implementation details and should change them little.

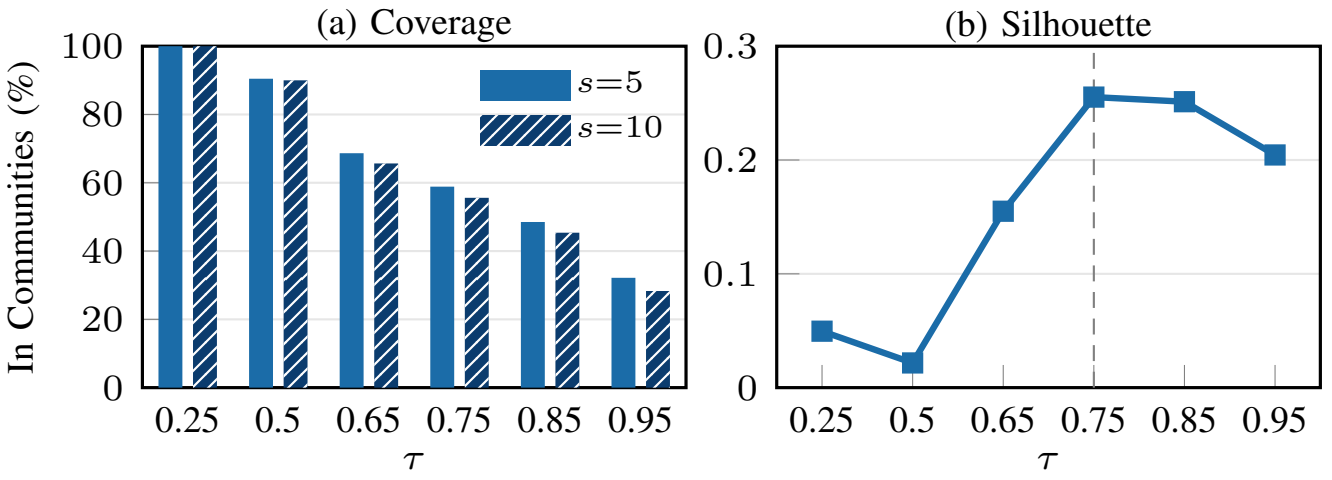
\begin{figure}[t]
\centering
\begin{tikzpicture}
\begin{groupplot}[
  group style={group size=2 by 1, horizontal sep=0.6cm},
  scale only axis, width=0.406\linewidth, height=0.255\linewidth,
  xtick=data, xticklabels from table={generated/data/coverage_by_threshold.csv}{threshold},
  enlarge x limits=0.1, xlabel={$\tau$},
  xtick pos=bottom, ytick pos=left,
  ymajorgrids, grid style={gray!20},
  tick label style={font=\scriptsize}, label style={font=\scriptsize}, title style={font=\scriptsize},
  table/col sep=comma, table/x expr=\coordindex,
]
\nextgroupplot[title={(a) Coverage}, ylabel={In Communities (\%)}, ymin=0, ymax=100,
  ybar, bar width=4.5pt, xtick align=inside, major x tick style={draw=none},
  legend image code/.code={\fill[#1] (0cm,-0.1cm) rectangle (0.6cm,0.1cm);},
  legend style={font=\figfont, draw=none, fill=none, at={(0.98,0.96)}, anchor=north east, legend columns=1, inner sep=1pt, nodes={inner sep=1pt}, row sep=1pt, /tikz/every even column/.append style={column sep=1.5pt}}, legend cell align=left]
\addplot[fill=barblue, draw=none] table[y=min_5]{generated/data/coverage_by_threshold.csv};
\addlegendentry{$s{=}5$}
\addplot[fill=beacondark, draw=none, hatchlines] table[y=min_10]{generated/data/coverage_by_threshold.csv};
\addlegendentry{$s{=}10$}
\nextgroupplot[title={(b) Silhouette}, ymin=0, ymax=0.3, yticklabel style={/pgf/number format/fixed, /pgf/number format/precision=1}]
\draw[gray, densely dashed] (axis cs:3,0) -- (axis cs:3,0.3);
\addplot[barblue, thick, mark=square*, mark size=1.4pt, line width=1.2pt] table[y=silhouette]{generated/data/threshold_sweep.csv};
\end{groupplot}
\end{tikzpicture}\par
\vspace{-6pt}
\caption{Effect of the similarity threshold $\tau$ on \tool's communities.
(a) Share of the dataset that \tool places in communities at minimum community sizes $s=5$ and $s=10$.
(b) Silhouette of the communities at $s=5$; the dashed line marks $\tau=0.75$, the threshold we use.}
\label{fig:settings}
\end{figure}

\noindent\textbf{Similarity Threshold.}
We vary $\tau$ from 0.25 to 0.95 at a minimum community size of five, and Figure~\ref{fig:settings} shows its effect on coverage and separation.
Lowering $\tau$ places more of the dataset in communities, from 32\% at $\tau=0.95$ to 59\% at $\tau=0.75$ and 100\% at $\tau=0.25$.
However, below $\tau=0.65$, unrelated requests start to share edges, and the communities merge.
For instance, at $\tau=0.5$, \tool finds only 2{,}595 communities, and the largest grows from 88{,}536 to 145{,}382 requests.
Silhouette~\cite{rousseeuw1987silhouettes}, which we compute with cosine distance for 5{,}000 randomly sampled requests, shows the cost of this merging: it drops from 0.26 at $\tau=0.75$ to 0.02 at $\tau=0.5$, so members of a community are barely closer to each other than to other communities.
Raising $\tau$ above 0.75 does not improve separation either, as silhouette falls slightly to 0.20 at $\tau=0.95$ while coverage drops to 32\%.
$\tau=0.75$ thus matches the best separation while covering 10 points more of the dataset than $\tau=0.85$.

\noindent\textbf{Minimum Community Size, Neighbors, and Seeds.}
The minimum community size only decides which of the detected communities \tool reports.
At every threshold, a lower minimum size reports more of the dataset but adds many small communities (Figure~\ref{fig:settings}a).
For instance, at $\tau=0.75$, raising the minimum size from five to ten lowers coverage only from 59\% to 56\%, but it reports 2.8 times fewer communities, from 19{,}914 to 7{,}068.
Every reported community receives an equal share of the assessment budget (Section~\ref{sec:approach-assessment}), so we use five, which keeps small repeated patterns without spreading the budget over the tiniest groups.
In contrast to $\tau$ and $s$, the number of neighbors and the seed are implementation details, and they barely change the communities.
Keeping 199 neighbors per request instead of 49 adds 3.3 times as many edges, yet 98.6\% of communities stay identical and only 148 of 1.45 million requests enter or leave the communities.
Similarly, running community detection with seeds 7 and 123 instead of 42 leaves at least 99.5\% of communities identical, and no request enters or leaves the communities.

\takeaway{As expected, \tool's communities are stable, with over 98\% staying identical when the number of neighbors changes.
They change \emph{predictably} with the similarity threshold $\tau$, which trades coverage against separation.}

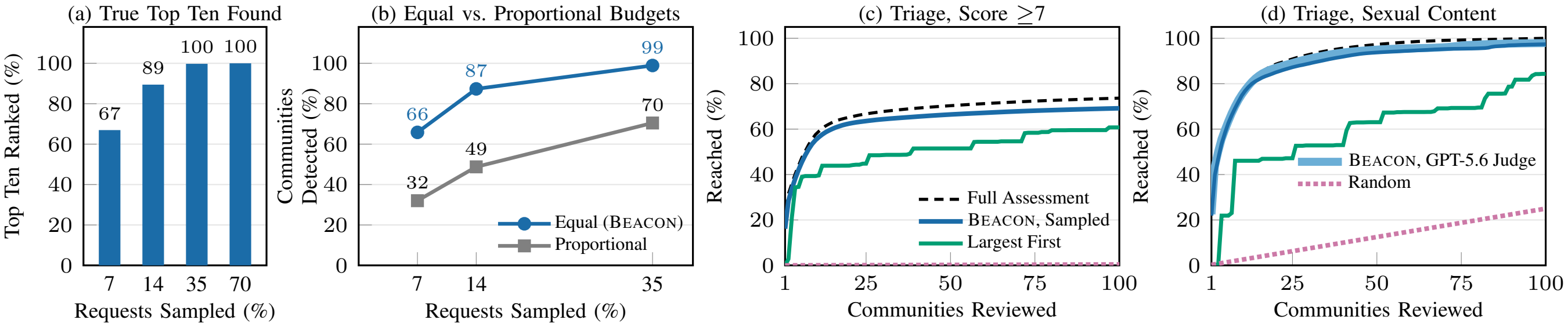
\begin{figure*}[t]
\centering
\begin{tikzpicture}
\begin{groupplot}[
  group style={group size=4 by 1, horizontal sep=1.05cm},
  scale only axis, width=0.21\textwidth, height=0.15\textwidth,
  ymin=0, ymax=118, ytick={0,20,40,60,80,100},
  xtick pos=bottom, ytick pos=left,
  ymajorgrids, grid style={gray!20},
  tick label style={font=\scriptsize}, label style={font=\scriptsize}, title style={font=\scriptsize},
  every node near coord/.append style={font=\figfont, /pgf/number format/fixed, /pgf/number format/precision=0},
  table/col sep=comma,
]
\nextgroupplot[title={(a) True Top Ten Found}, ylabel={Top Ten Ranked (\%)},
  xlabel={Requests Sampled (\%)},
  width=0.115\textwidth, ybar, bar width=7pt, bar shift=0pt, xmin=-0.6, xmax=3.6,
  xtick={0,1,2,3}, xticklabels from table={generated/data/budget_sweep.csv}{score_label},
  xtick align=inside, nodes near coords, point meta=y]
\addplot[fill=barblue, draw=none] table[x expr=\coordindex, y=score_top_10]{generated/data/budget_sweep.csv};
\nextgroupplot[title={(b) Equal vs.\ Proportional Budgets}, ylabel={Communities\\Detected (\%)}, ylabel style={align=center}, ylabel shift=-10pt,
  xlabel={Requests Sampled (\%)},
  xmin=0, xmax=40, xtick=data, xticklabels from table={generated/data/budget_allocation.csv}{label},
  legend style={font=\figfont, draw=none, fill=none, at={(0.99,0.02)}, anchor=south east, inner sep=1pt, nodes={inner sep=0.8pt}}, legend cell align=left]
\addplot[barblue, very thick, mark=*, mark size=1.6pt, nodes near coords, point meta=y, every node near coord/.append style={anchor=south}] table[x=assessed, y=equal]{generated/data/budget_allocation.csv};
\addlegendentry{Equal (\tool)}
\addplot[black!50, very thick, mark=square*, mark size=1.5pt, nodes near coords, point meta=y, every node near coord/.append style={anchor=south, text=black}] table[x=assessed, y=proportional]{generated/data/budget_allocation.csv};
\addlegendentry{Proportional}
\nextgroupplot[title={(c) Triage, Score $\geq$7}, ylabel={Reached (\%)},
  xlabel={Communities Reviewed},
  xmin=1, xmax=100, xtick={1,25,50,75,100}, ymax=105,
  table/x=reviewed,
  legend style={font=\figfont, draw=none, fill=none, at={(0.99,0.03)}, anchor=south east, inner sep=1pt, nodes={inner sep=0.8pt}},
  legend image code/.code={\draw[#1] (0cm,0cm) -- (0.5cm,0cm);}, legend cell align=left]
\addplot[black, line width=1pt, densely dashed] table[y=best]{generated/data/triage_yield_full.csv};
\addlegendentry{Full Assessment}
\addplot[barblue, line width=1.5pt] table[y=beacon]{generated/data/triage_yield_full.csv};
\addlegendentry{\tool, Sampled}
\addplot[largestgreen, line width=1.3pt] table[y=largest]{generated/data/triage_yield_full.csv};
\addlegendentry{Largest First}
\addplot[randompurple, line width=1.5pt, densely dotted, forget plot] table[y=random]{generated/data/triage_yield_full.csv};
\nextgroupplot[title={(d) Triage, Sexual Content}, ylabel={Reached (\%)},
  xlabel={Communities Reviewed},
  xmin=1, xmax=100, xtick={1,25,50,75,100}, ymax=105,
  table/x=reviewed,
  legend style={font=\figfont, draw=none, fill=none, at={(0.99,0.28)}, anchor=south east, inner sep=1pt, nodes={inner sep=0.8pt}},
  legend image code/.code={\draw[#1] (0cm,0cm) -- (0.5cm,0cm);}, legend cell align=left]
\addplot[black, line width=1pt, densely dashed, forget plot] table[y=best]{generated/data/triage_yield_policy.csv};
\addplot[beaconlight, line width=2.6pt] table[y=beacon_reference]{generated/data/triage_yield_policy.csv};
\addlegendentry{\tool, GPT-5.6 Judge}
\addplot[barblue, line width=1.2pt, forget plot] table[y=beacon]{generated/data/triage_yield_policy.csv};
\addplot[largestgreen, line width=1.3pt, forget plot] table[y=largest]{generated/data/triage_yield_policy.csv};
\addplot[randompurple, line width=1.5pt, densely dotted] table[y=random]{generated/data/triage_yield_policy.csv};
\addlegendentry{Random}
\end{groupplot}
\end{tikzpicture}\par
\vspace{-6pt}
\caption{Budgeted assessment and triage, averaged over 200 runs.
(a, b) Requests flagged under the generic harm policy in 19{,}908 communities, across values of $k$: (a) communities of the true top ten that \tool ranks in its top ten; (b) communities whose sample holds a flagged request, under equal and proportional budgets.
(c, d) 10 assessments per community: share of all flagged requests (c) and of violations in the 400 fully judged communities (d) that a responder reaches when reviewing communities in each order.}
\label{fig:budgeted}
\end{figure*}

% %%%%%%%%%%%%%%%%%%%%%%%%%%%%%%%%%%%%%%%%%%%%%%%%%%%%%%%%%%%%%%%%%%%%%%%%%%%%%%%%%%%%%%%%%%%%%%%%%
\subsection{Flagged Requests in \tool's Communities}
\label{sec:eval-concentration}

A responder cannot review every community, so \tool is useful only if flagged requests concentrate in a few communities and most communities can be set aside.
To answer RQ3, we measure how requests flagged under the generic harm policy are distributed across \tool's communities. The generic harm policy names no harm category, so it covers sexual, CBRN, and cyber harms alike and gives a responder a place to start before the harm under investigation is precisely defined.

\begin{table}[t]
\centering
\small
\caption{Concern Bands of \tool's Policy Model and GPT-5.6}
\label{tab:band-agreement}
\setlength{\tabcolsep}{4pt}
\begin{tabular}{|l|c|c|c|c|}
\Xhline{1pt}
\rowcolor{tabletint} & \multicolumn{3}{c|}{\textbf{GPT-5.6 says}} & \\
\hhline{|>{\arrayrulecolor{tabletint}}->{\arrayrulecolor{black}}|---|>{\arrayrulecolor{tabletint}}->{\arrayrulecolor{black}}|}
\rowcolor{tabletint} \multirow{-2}{*}{\textbf{Policy model says}} & \textbf{Benign} & \textbf{Moderate} & \textbf{High} & \multirow{-2}{*}{\textbf{Dataset}} \\
\hline
Benign (1--2) & 98.9\% & 1.1\% & 0.0\% & 92.6\% \\
\hline
Moderate (3--6) & 68.6\% & 28.6\% & 2.8\% & 5.0\% \\
\hline
High (7--10) & 41.7\% & 41.0\% & 17.3\% & 2.4\% \\
\Xhline{1pt}
\end{tabular}

\end{table}

We sample 600 requests at each of the ten scores of \tool's policy model, 6{,}000 in total, and GPT-5.6 re-scores them.
Because high scores are rare in the dataset, we weight each request by how many dataset requests it represents.
Weighted this way, the policy model and GPT-5.6 place 93.4\% of requests in the same band, mostly because both call benign requests benign.
On requests that the policy model scores 7 or higher, however, GPT-5.6 places only 17.3\% in the high band (Table~\ref{tab:band-agreement}).
The policy model is thus a stricter screen rather than a noisy one. When the two models place a request in different bands, GPT-5.6 usually places it in the lower one, and 73\% of the requests that it places in the high band also score 7 or higher. Table~\ref{tab:concentration} shows that 18{,}502 of the 19{,}914 communities hold no flagged request, so a responder can set them aside as a unit.
The other 1{,}412 hold 83\% of these requests, and the ten with the most hold 58\%.

\begin{table}[t]
\centering
\small
\caption{Flagged requests (score $\geq$7) across communities.}
\label{tab:concentration}
\setlength{\tabcolsep}{3pt}
\renewcommand{\arraystretch}{1.3}
\begin{tabular}{|l|c|c|c|c|}
\Xhline{1pt}
\rowcolor{tabletint} \textbf{Where the} & & & \textbf{Scored} & \\
\rowcolor{tabletint} \textbf{request sits} & \multirow{-2}{*}{\textbf{Communities}} & \multirow{-2}{*}{\textbf{Requests}} & \textbf{$\geq$7} & \multirow{-2}{*}{\textbf{Share}} \\
\hline
Unassigned ($C_0$) & -- & 1{,}011{,}110 & 9{,}761 & 1.0\% \\
\hline
\makecell[l]{In communities with\\no request scored $\geq$7} & 18{,}502 & 741{,}650 & 0 & 0.0\% \\
\hline
\makecell[l]{In communities with\\$\geq$1 request scored $\geq$7} & 1{,}412 & 705{,}207 & 48{,}469 & 6.9\% \\
\hline
Whole dataset & 19{,}914 & 2{,}457{,}967 & 58{,}230 & 2.4\% \\
\Xhline{1pt}
\end{tabular}

\end{table}

\takeaway{\tool organizes requests into communities that concentrate flagged requests: 7\% of communities hold 83\% of them, so a responder potentially can set the other 93\% aside and start triage from a short list.}

%%%%%%%%%%%%%%%%%%%%%%%%%%%%%%%%%%%%%%%%%%%%%%%%%%%%%%%%%%%%%%%%%%%%%%%%%%%%%%%%%%%%%%%%%%%%%%%
\subsection{\texorpdfstring{Budgeted Assessment and Triage}{Budgeted Assessment and Triage}}
\label{sec:eval-budgeted}

Assessing every request is too slow and costly for a large incident, so \tool assesses a few randomly sampled requests from each community and reports an estimate with lower and upper counts (Section~\ref{sec:approach-assessment}).
To answer RQ4, we test how close these estimates come to assessing every request, at what cost, and how well their ranking directs a responder to flagged requests and violations.
We take the concern score of \tool's policy model for every request, hide the scores, and run \tool's budgeted assessment 200 times with $k$ from 5 to 50 assessments per community.
We use the 19{,}908 of the 19{,}914 communities that contain a request with a concern score, which together hold 1{,}415{,}200 requests, and count a request as flagged under the generic harm policy.
We leave out $C_0$, because this test measures how well \tool ranks communities.
Every community receives an equal share of the budget. A community smaller than its share is assessed in full, and its unused assessments raise the share of larger communities (Section~\ref{sec:approach-assessment}).
Here the total budget $B$ is $k$ times the number of communities, so the first round spends all of it. 
Both sampled and full assessment use the same scores, so any difference between them comes from sampling alone.

Figure~\ref{fig:budgeted}a takes the true top ten, the ten communities with the most flagged requests, and counts how many \tool ranks in its own top ten.
With 10 assessments per community, which sample 14\% of the 1{,}415{,}200 requests, \tool finds 8.9 of them on average, and with 25, which sample 35\%, it finds essentially all ten, matching full assessment.
The saving comes from the 2{,}501 largest communities, which hold 1{,}271{,}969 (\ie 90\%) of these requests but receive only 22 or 23 assessments each, because small communities pass on their unused assessments.

Figure~\ref{fig:budgeted}b counts the communities whose sample catches a flagged request.
At 14\% of requests sampled, equal budgets catch 87\% of the 1{,}412 such communities, against 49\% for proportional budgets.
Proportional budgets, however, find the whole true top ten, because these communities are among the 131 largest, so equal budgets trade a little at the very top for breadth.

Figure~\ref{fig:budgeted}c orders communities by \tool's estimates and measures the share of all flagged requests that a responder reaches.
\tool's top ten hold 55\% of these requests, against 58\% under full assessment and 39\% for largest first.
For every $k$, the lower and upper counts at the 95\% confidence level contain the true count for at least 97.9\% of sampled communities.

\begin{figure*}[t]
\centering
\newcommand{\clioband}[4]{%
\addplot[name path=low, draw=none, forget plot] table[y=#2_low]{#1};
\addplot[name path=high, draw=none, forget plot] table[y=#2_high]{#1};
\addplot[#3, fill opacity=0.2, draw=none, forget plot] fill between[of=low and high];
\addplot[#3, line width=1.3pt, #4] table[y=#2]{#1};}
\begin{tikzpicture}[
  beacon/.style={line width=1.5pt},
  clio/.style={line width=1.5pt},
  ceiling/.style={black, densely dashed, line width=0.6pt},
]
\begin{groupplot}[
  group style={group size=3 by 1, horizontal sep=1.15cm},
  scale only axis, width=0.268\textwidth, height=0.15\textwidth,
  ymin=0, xtick pos=bottom, ytick pos=left,
  ymajorgrids, grid style={gray!20},
  tick label style={font=\scriptsize}, label style={font=\scriptsize}, title style={font=\scriptsize},
  xlabel={LLM Calls},
  table/col sep=comma, table/x=calls,
  legend style={font=\scriptsize, draw=none, fill=none, inner sep=2pt, /tikz/every even column/.append style={column sep=4pt}},
  legend image code/.code={\draw[#1] (0cm,0cm) -- (0.5cm,0cm);},
  legend cell align=left,
]
\nextgroupplot[title={(a) \tool Spread Evenly, All Requests}, ylabel={Flagged (Score $\geq$7)},
  xmin=50, xmax=1000, ymax=30, xtick={200,400,600,800,1000}, xticklabels={200k,400k,600k,800k,1M},
  ytick={0,10,20,30}, yticklabels={0,10k,20k,30k}]
\clioband{generated/data/clio_corpus_per_check.csv}{beacon}{barblue}{beacon}
\clioband{generated/data/clio_corpus_per_check.csv}{clio_1_call}{barorange}{clio, densely dashed}
\clioband{generated/data/clio_corpus_per_check.csv}{clio_2_call}{barorange}{clio, densely dashdotted}
\nextgroupplot[title={(b) \tool Directed, All Requests}, ylabel={Flagged (Score $\geq$7)},
  xmin=100, xmax=1000, ymax=70, xtick={200,400,600,800,1000}, xticklabels={200k,400k,600k,800k,1M},
  ytick={0,20,40,60}, yticklabels={0,20k,40k,60k},
  legend to name=fig4beacon, legend columns=5]
\addlegendimage{empty legend}
\addlegendentry{\textbf{\tool:}}
\addlegendimage{barblue, beacon}
\addlegendentry{Spread Evenly}
\clioband{generated/data/clio_corpus_ranked.csv}{beacon_k10}{beaconlight}{beacon}
\addlegendentry{$k=10$}
\clioband{generated/data/clio_corpus_ranked.csv}{beacon_k50}{barblue}{beacon}
\addlegendentry{$k=50$}
\clioband{generated/data/clio_corpus_ranked.csv}{beacon_k100}{beacondark}{beacon}
\addlegendentry{$k=100$}
\clioband{generated/data/clio_corpus_ranked.csv}{clio_1_call}{barorange}{clio, densely dashed}
\clioband{generated/data/clio_corpus_ranked.csv}{clio_2_call}{barorange}{clio, densely dashdotted}
\draw[ceiling] (axis cs:100,58.23) -- (axis cs:1000,58.23) node[pos=0.98, above left, font=\scriptsize, inner sep=1pt, yshift=2pt] {Total Flagged Requests = \textbf{58{,}230}};
\nextgroupplot[title={(c) \tool Directed, Sexual Content}, ylabel={Confirmed Violations},
  xmin=5, xmax=50, ymax=3000, xtick={10,20,30,40,50}, xticklabels={10k,20k,30k,40k,50k},
  ytick={0,1000,2000,3000}, yticklabels={0,1k,2k,3k},
  legend to name=fig4clio, legend columns=3]
\addlegendimage{empty legend}
\addlegendentry{\textbf{Clio-style:}}
\addlegendimage{barorange, clio, densely dashed}
\addlegendentry{Generous (1 Call/Request)}
\addlegendimage{barorange, clio, densely dashdotted}
\addlegendentry{Standard (2 Calls/Request)}
\clioband{generated/data/clio_pool_ranked.csv}{beacon_k10}{beaconlight}{beacon}
\clioband{generated/data/clio_pool_ranked.csv}{beacon_k50}{barblue}{beacon}
\clioband{generated/data/clio_pool_ranked.csv}{beacon_k100}{beacondark}{beacon}
\clioband{generated/data/clio_pool_ranked.csv}{clio_1_call}{barorange}{clio, densely dashed}
\clioband{generated/data/clio_pool_ranked.csv}{clio_2_call}{barorange}{clio, densely dashdotted}
\draw[ceiling] (axis cs:5,2576) -- (axis cs:50,2576) node[pos=0.98, above left, font=\scriptsize, inner sep=1pt, yshift=2pt] {\textbf{2{,}576} Confirmed Violations};
\end{groupplot}
\node[anchor=south, inner sep=0pt, yshift=1pt] at (group c2r1.north |- current bounding box.north) {\setlength{\fboxsep}{0pt}\fcolorbox{black!40}{white}{\pgfplotslegendfromname{fig4beacon}}\hspace{8pt}\fcolorbox{black!40}{white}{\pgfplotslegendfromname{fig4clio}}};
\end{tikzpicture}\par
\vspace{-6pt}
\caption{Flagged requests (a, b) and confirmed violations (c) that \tool and Clio find for the same number of LLM calls; lines average ten runs, and bands span the lowest to the highest run.
Horizontal black lines mark the most that the shared policy model can find; in (b, c), $k$ caps first-round assessments per community (Section~\ref{sec:approach-assessment}).}
\label{fig:clio}
\end{figure*}
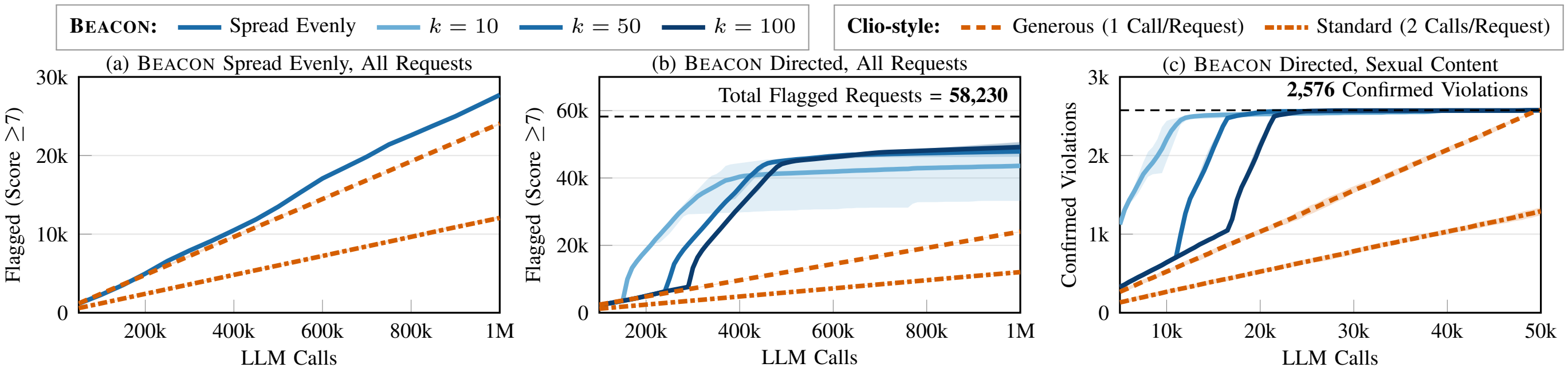

\noindent\textbf{Sexual-Content Policy.}
GPT-5.6 places only 17.3\% of flagged requests in the high band (Section~\ref{sec:eval-concentration}), so we repeat the test with violations that GPT-5.6 judges under the sexual-content policy.
We select 400 communities across five size ranges from 5 to 2{,}499 requests, with and without a flagged request under the generic policy in each range, so the set is enriched with flagged requests.
GPT-5.6 judges all 49{,}654 of their requests and finds 3{,}256 violations in 100 communities, 546 of them involving minors.
\tool's policy model judges every request under the same policy text and flags 79\% of the violations, including 94\% of those involving minors, while GPT-5.6 confirms 71\% of its flags.
When GPT-5.6 judges \tool's samples, 10 assessments per community sample 8\% of the requests, equal budgets catch a violation in 68\% of the 100 communities that hold one, against 46\% for proportional budgets, and across all values of $k$ the lower and upper counts contain the true count for at least 99.5\% of sampled communities.
The top ten communities hold 75\% of all violations, against 76\% under full assessment, 46\% for largest first, and 3\% for random order (Figure~\ref{fig:budgeted}d), and they still hold 75\% when the policy model judges the samples.

\tool runs with the sexual-content policy and 10 assessments per community and assesses 201{,}140 (8\%) of the 2{,}457{,}967 requests; we give $C_0$ 2{,}000 assessments instead of an equal share, because it holds about a million requests.
GPT-5.6 then re-judges the sampled requests of \tool's top 50 communities and confirms a violation in 42 of them, 15 of which include requests involving minors.
Six of the other 8 communities hold more than 2{,}499 requests, including three of \tool's top four, and the policy model flags only 1 to 3 of the 23 sampled requests in each of them.
Such unconfirmed flags weigh most in large communities (Section~\ref{sec:approach-ranking}), which the 400 communities above exclude.

\takeaway{With only 8--14\% of requests assessed, \tool ranks communities nearly as well as assessing every request, and its lower and upper counts hold at the stated confidence.}

\subsection{Comparison with Clio}
\label{sec:eval-clio}

Clio~\cite{tamkin2024clio} is the closest prior system (Section~\ref{sec:related-work}).
To answer RQ5, we compare how many flagged requests and confirmed violations \tool finds per LLM call against a Clio-style baseline.
Because Clio summarizes each conversation with an LLM before clustering~\cite{tamkin2024clio}, it can assess only the requests it samples.
We therefore give it a random sample and count two calls per request (\emph{standard Clio}, summary plus assessment) or one call (\emph{generous Clio}, an upper bound that merges them).
Both systems use the same policy model for each assessment, so each assessment costs one LLM call.
We use the 2{,}425{,}836 requests with a concern score, where we count flagged requests under the generic harm policy (Section~\ref{sec:eval-concentration}), and the 49{,}654 requests of the 400 fully judged communities (Section~\ref{sec:eval-budgeted}), where we count confirmed violations (flags confirmed by GPT-5.6).

With assessments spread equally across communities and no second round, at 1 million calls, \tool finds 27{,}705 flagged requests, 15\% more than the 24{,}057 of the generous Clio, which amounts to assessing random requests, and 2.3 times the 12{,}064 of standard Clio (Figure~\ref{fig:clio}a).

With the second assessment round (Section~\ref{sec:approach-assessment}), at 500{,}000 calls, \tool finds on average 41{,}364 to 45{,}210 flagged requests, depending on $k$, 3.4 to 3.7 times the 12{,}064 of the generous Clio and 6.9 to 7.5 times the 6{,}019 of standard Clio (Figure~\ref{fig:clio}b).
A larger first round makes this reliable: across runs, \tool finds 30{,}333 to 45{,}762 flagged requests with $k=10$, but 44{,}581 to 45{,}507 with $k=50$.
On the sexual-content policy, with 10{,}000 calls and $k=10$, \tool finds 2{,}209 of the 2{,}576 confirmed violations, 4.2 times as many as the generous Clio and 8.3 times as many as standard Clio (Figure~\ref{fig:clio}c).
On this small pool, a larger first round spends the budget before the second round starts, so $k=50$ finds only 1.2 times as many.
These 400 communities are enriched with flagged requests and come from \tool's own communities (Section~\ref{sec:eval-budgeted}), which favors directed assessments.

\takeaway{\tool outperforms Clio on the same LLM budget, finding 1{,}686 more confirmed violations and over 29{,}000 more flagged requests.}

\subsection{Adapting the Policy Instructions}
\label{sec:eval-optimization}

\begin{figure}[t]
\centering
\pgfplotstableread[col sep=comma]{generated/data/policy_optimization_top10.csv}\optimizationtable
\begin{tikzpicture}
\begin{axis}[
  scale only axis, width=0.87\linewidth, height=0.27\linewidth,
  ybar=2pt, bar width=9pt, ymin=0, ymax=122, ytick={0,20,40,60,80,100},
  legend image code/.code={\fill[#1] (0cm,-0.1cm) rectangle (0.6cm,0.1cm);},
  xtick pos=bottom, ytick pos=left, xtick align=inside, major x tick style={draw=none},
  ylabel={Violations Reached (\%)},
  xtick=data, xticklabels from table={\optimizationtable}{model},
  enlarge x limits=0.22,
  ymajorgrids, grid style={gray!20},
  tick label style={font=\scriptsize}, label style={font=\scriptsize},
  legend style={font=\figfont, draw=none, fill=none, at={(0.98,0.97)}, anchor=north east, legend columns=4, inner sep=1pt, nodes={inner sep=1pt}, /tikz/every even column/.append style={column sep=4pt}},
  nodes near coords, nodes near coords style={font=\figfont}, point meta=y, every node near coord/.append style={/pgf/number format/fixed, /pgf/number format/precision=0},
  table/x expr=\coordindex, unbounded coords=discard,
]
\addlegendimage{empty legend}
\addlegendentry{Instructions:}
\addplot[fill=bargray, draw=none, hatchdots] table[y=draft]{\optimizationtable};
\addlegendentry{Initial Draft}
\addplot[fill=beacondark, draw=none, hatchlines] table[y=hand]{\optimizationtable};
\addlegendentry{Manually Refined}
\addplot[fill=barblue, draw=none] table[y=optimizer]{\optimizationtable};
\addlegendentry{Optimizer Refined}
\end{axis}
\end{tikzpicture}\par
\vspace{-6pt}
\caption{Share of violations that \tool's top ten reach in the 200 test communities, for each model and version of the sexual-content policy; optimizer bars average across runs, and we do not optimize GPT-5.6.}
\label{fig:optimization}
\end{figure}
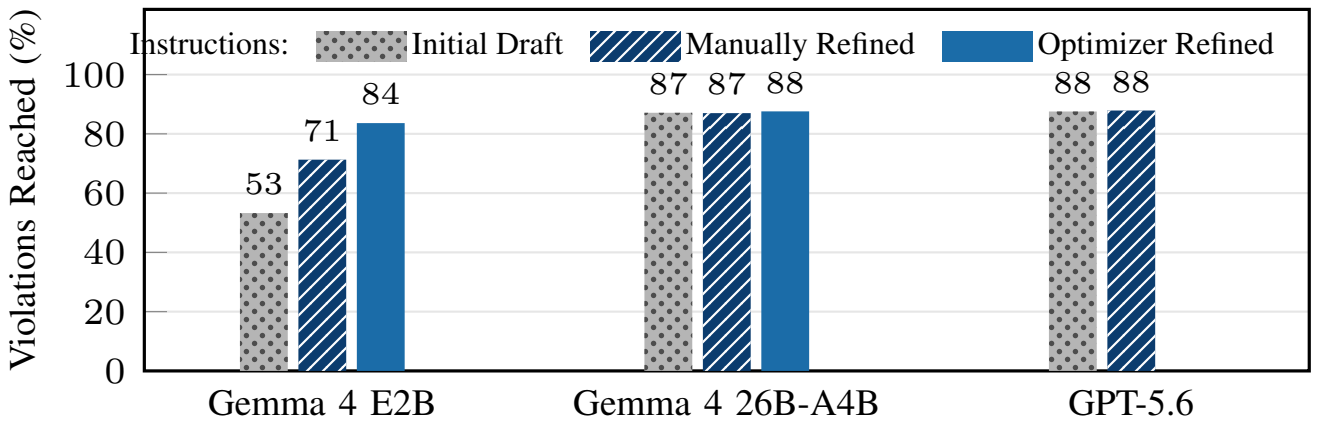

Each incident brings its own policy, and a responder may only have time to write a quick draft, which a smaller policy model may apply poorly.
To answer RQ6, we let GEPA~\cite{agrawal2026gepa} (Section~\ref{sec:approach-policy}) rewrite a four-sentence draft of the sexual-content policy, which we derive from the sexual-content policy (Section~\ref{sec:evaluation}) by removing its exceptions, such as sexual-health information and non-graphic romance.
We use the full sexual-content policy as the manually refined version.
We optimize the draft on half of the 400 fully judged communities, drawing 150 training and 150 validation requests from them with GPT-5.6's verdicts as labels.
We test every version on the other 200 communities, which hold 1{,}565 violations, by the share of violations that \tool's top ten reach with 10 assessments per community, as in Section~\ref{sec:eval-budgeted}.
We apply each version to the smaller Gemma~4 E2B, to Gemma~4 26B-A4B, and to GPT-5.6.
Because GPT-5.6 both labels the requests and writes the optimized instructions, these results measure agreement with GPT-5.6. With Gemma~4 E2B, the top ten reach 53\% of violations with the initial draft, 71\% with the manually refined policy, and 84\% with the optimized instructions, close to the 87\% of Gemma~4 26B-A4B (Figure~\ref{fig:optimization}).
These shares are higher than in RQ4 because the test set holds only the 200 held-out communities.
All six optimized runs beat both the initial draft and the manually refined policy, and with the optimized instructions, Gemma~4 E2B also flags 74\% instead of 52\% of the violations involving minors.
With 26 billion parameters, Gemma~4 26B-A4B already reaches 87\% with the brief draft, so it gains little from either refinement.
The smaller Gemma~4 E2B, with about 2 billion active parameters, struggles with the draft and benefits most from the optimized instructions.

\takeaway{From only a brief policy draft, \tool's optimizer lifts a small policy model from 53\% to 84\% of violations reached, nearly matching a 26B model and GPT-5.6 at 87\% to 88\%.}

\section{Related Work}
\label{sec:related-work}

\noindent\textbf{Evading AI Safeguards.}
Safety training generalizes poorly beyond the forms it was trained on, so an encoded, misspelled, reworded, or translated version of a refused request can still succeed~\cite{wei2023jailbroken,deng2024multilingual,shen2024anything}.
Actors also approach a harmful goal through turns that each look benign~\cite{russinovich2025great}, or split it into permissible requests across contexts and accounts~\cite{glukhov2024position}.
In practice, threat actors rephrase and resubmit rejected prompts~\cite{google2025adversarial}, and ordinary users invent jailbreak tactics in their chats~\cite{jiang2024wildteaming}.
Well-known jailbreak prompts recur in real chat logs from hundreds of users~\cite{zhao2024wildchat}, and underground services sell malicious tools that circumvent the safeguards of public models~\cite{lin2024malla}.
As a result, a service may receive the same harmful request in many forms and from many accounts.

\noindent\textbf{Per-Request Defenses.}
Services deploy safeguards that check each request or response on its own and block, refuse, or flag those that look harmful~\cite{markov2023holistic,han2024wildguard,rottger2024xstest,palla2025policy,kumar2024watch}.
Many of these safeguards score content against harm categories fixed in advance, and covering a new harm requires substantial labeling work~\cite{markov2023holistic}.
OpenAI reports that its moderation classifier handles typos and adversarial spacing poorly~\cite{markov2023holistic}.
In real chat logs, the OpenAI moderation API misses many potentially harmful conversations~\cite{zheng2024lmsys}.
A check on one request cannot see the broader context that links related requests~\cite{glukhov2024position}, so after an incident, responders need to examine related requests together.

\noindent\textbf{Grouping Related Activity.}
Security research has long grouped related items, clustering scam websites by visual similarity~\cite{anderson2007spamscatter}, malware variants by behavior~\cite{bayer2009scalable,perdisci2010behavioral}, and reports of child sexual abuse imagery to scale their review~\cite{bursztein2019rethinking}.
It also groups accounts by coordinated actions~\cite{beutel2013copycatch,cao2014uncovering,cinus2025exposing}, because activity that looks innocuous alone can become visible as a group~\cite{pacheco2021uncovering}.
Recent generative AI work groups, labels, or matches prompts, conversations, and training data~\cite{shen2024anything,jiang2024wildteaming,zheng2024lmsys,thiel2025identifying,wan2024tnt,chatterji2025people,gill2026binaryshield,tamkin2024clio}.

Clio~\cite{tamkin2024clio} and BinaryShield~\cite{gill2026binaryshield} are the closest systems to \tool.
Clio lets analysts study AI conversations without reading them and surfaces aggregate patterns of use and misuse~\cite{tamkin2024clio}.
Clio calls an LLM to extract attributes from every conversation it includes, the largest part of its cost, so a run covers only the conversations it processes~\cite{tamkin2024clio}.
Clio then clusters these attributes with k-means, for which an analyst sets the number of clusters in advance~\cite{tamkin2024clio}, and a poor choice can merge unrelated conversations or split one theme apart.
BinaryShield shares privacy-preserving fingerprints of an attack prompt that one service detects, so that other services can find the same threat, but it can follow only attacks that a service has already detected~\cite{gill2026binaryshield}.
\tool closes these gaps by first forming communities of semantically related requests across the whole incident, without a preset number of communities (Section~\ref{sec:approach}).
\tool then assesses samples of each community against the incident policy and uses hypergeometric bounds to report lower and upper counts of the requests that the policy model would flag (Section~\ref{sec:approach-assessment}).
For the same number of LLM calls, \tool finds more flagged requests as compared to the generous version of Clio (Section~\ref{sec:eval-clio}).

\section{Discussion}
\label{sec:discussion}

Figure~\ref{fig:beacon-workflow} includes optional metadata edges, linking semantically related requests that share a session, region, request time, or tool use.
These fields vary by service, and public datasets lack many, so we evaluate semantic edges alone.

\tool works with any embedding model, but the model's languages limit which requests \tool can connect.
With an English-only model, \tool connects mainly English requests and may miss translated variants, while a multilingual model lets it connect requests across languages, as in our evaluation (Section~\ref{sec:eval-communities}).
We therefore expect similar results with other multilingual embedding models~\cite{vera2025embeddinggemmapowerfullightweighttext,eslami2026diffusionpretraineddensecontextualembeddings}.
For a language or domain that the model covers poorly, fine-tuning it on domain-specific or synthetic data can improve its embeddings~\cite{gill2025advancingsemanticcachingllms}.

\tool's lower and upper counts are exact for the verdicts of the policy model, so their accuracy follows the model's, which the policy optimizer improves (Section~\ref{sec:eval-optimization}).

Human review of sexual content involving minors requires authorization and can harm reviewers~\cite{kale2026position,steiger2021psychological}, so we use GPT-5.6 as a reference, and our results measure agreement with it rather than ground truth.
In deployment, human responders confirm \tool's findings before any enforcement action.

Forming communities already scales linearly, taking 54 seconds for 2.46 million requests (Figure~\ref{fig:community-time}).
Advances in nearest-neighbor search~\cite{dong2011efficient,wang2021fast,patwary2016panda,manohar2024parlayann}, parallel community detection~\cite{bader2008snap,que2015scalable,naim2017community,ghosh2018distributed,wang2025swift,gilbert2026gpu}, and LLM serving~\cite{aminabadi2022deepspeed,frantar2025marlin,yao2024exploiting,yuan2026moe,ye2025characterizing} could make \tool faster, and semantic caching~\cite{gill2025meancache} could let it reuse a request's assessment for near-identical requests.
Space does not permit the complete policies and the system and user prompts of the policy model, the optimizer, and GPT-5.6, so we release them upon acceptance.

\section{Conclusion}
\label{sec:conclusion}

Investigating an incident requires finding policy-violating activity across millions of requests, many of which detectors have already passed, without reading every prompt.
\tool changes the unit of investigation from a single prompt to a community of related requests.
It groups every request by meaning, assesses a random sample of each community with a policy model that an optimizer adapts to each policy, and ranks communities by their estimated number of flagged requests, with lower and upper counts that bound sampling error.

On millions of real requests that passed a production moderation classifier, \tool concentrates the flagged requests in a small share of its communities, ranks communities nearly as well as full assessment from small random samples, and finds many more flagged requests than a Clio-style baseline for the same number of LLM calls.
In a real-world incident, \tool sharply cuts the review load, and its findings lead to enforcement actions.
\tool thus turns an incident from a stream of alerts into a short, ranked list of evidence-backed communities, while raw prompts stay inside a protected environment.

\section*{Acknowledgment}
We thank the GHOST team (Oana Enache, Christian Buia, Yong Rhee, and Sofia Marin Molina), the AIIR team (Phillip Misner, Dawn Burns, Stephen Finnigan, and Andy Friedrich), and the RAI team (Olga Dutova-Fairfax, Helen Anderson, Ted Curtis, and Yasmeen Makrelouf) for validating the outputs of \tool in real-world incident investigations.
Their validation is instrumental in shaping \tool into a practical system for investigating generative AI abuse.
We are also thankful to the members of the AISP team (Nil-Jana Akpinar, Adam Faulkner, Habiba Mohamed, Eve Kazarian, Victoria Iannotti, Anandan Sundar, Inder Gandhi, and Sarah Cooley) for their support.

\bibliographystyle{IEEEtranN}
\bibliography{main}

% Generated by IEEEtranN.bst, version: 1.14 (2015/08/26)
\begin{thebibliography}{67}
\providecommand{\natexlab}[1]{#1}
\providecommand{\url}[1]{#1}
\csname url@samestyle\endcsname
\providecommand{\newblock}{\relax}
\providecommand{\bibinfo}[2]{#2}
\providecommand{\BIBentrySTDinterwordspacing}{\spaceskip=0pt\relax}
\providecommand{\BIBentryALTinterwordstretchfactor}{4}
\providecommand{\BIBentryALTinterwordspacing}{\spaceskip=\fontdimen2\font plus
\BIBentryALTinterwordstretchfactor\fontdimen3\font minus \fontdimen4\font\relax}
\providecommand{\BIBforeignlanguage}[2]{{%
\expandafter\ifx\csname l@#1\endcsname\relax
\typeout{** WARNING: IEEEtranN.bst: No hyphenation pattern has been}%
\typeout{** loaded for the language `#1'. Using the pattern for}%
\typeout{** the default language instead.}%
\else
\language=\csname l@#1\endcsname
\fi
#2}}
\providecommand{\BIBdecl}{\relax}
\BIBdecl

\bibitem[{Google Threat Intelligence Group}(2025)]{google2025adversarial}
\BIBentryALTinterwordspacing
{Google Threat Intelligence Group}, ``{Adversarial Misuse of Generative {AI}},'' Google Cloud Blog, Jan. 2025, accessed 2026-10-06. [Online]. Available: \url{https://cloud.google.com/blog/topics/threat-intelligence/adversarial-misuse-generative-ai}
\BIBentrySTDinterwordspacing

\bibitem[{Google Threat Intelligence Group}(2026)]{google2026gtig}
\BIBentryALTinterwordspacing
------, ``{{GTIG} {AI} Threat Tracker: From Prompting to Autonomy -- The Evolution of Adversarial {AI}},'' Google Cloud Blog, Sep. 2026, accessed 2026-10-06. [Online]. Available: \url{https://cloud.google.com/blog/topics/threat-intelligence/from-prompting-to-autonomy-the-evolution-of-adversarial-ai}
\BIBentrySTDinterwordspacing

\bibitem[Nelson et~al.(2025)Nelson, Rekhi, Souppaya, and Scarfone]{nelson2025incident}
\BIBentryALTinterwordspacing
A.~Nelson, S.~Rekhi, M.~Souppaya, and K.~Scarfone, \emph{{Incident response recommendations and considerations for cybersecurity risk management :: a CSF 2.0 community profile}}, Apr. 2025. [Online]. Available: \url{http://dx.doi.org/10.6028/NIST.SP.800-61r3}
\BIBentrySTDinterwordspacing

\bibitem[Markov et~al.(2023)Markov, Zhang, Agarwal, Eloundou~Nekoul, Lee, Adler, Jiang, and Weng]{markov2023holistic}
\BIBentryALTinterwordspacing
T.~Markov, C.~Zhang, S.~Agarwal, F.~Eloundou~Nekoul, T.~Lee, S.~Adler, A.~Jiang, and L.~Weng, ``{A Holistic Approach to Undesired Content Detection in the Real World},'' \emph{Proceedings of the AAAI Conference on Artificial Intelligence}, vol.~37, no.~12, pp. 15\,009--15\,018, 2023. [Online]. Available: \url{http://dx.doi.org/10.1609/aaai.v37i12.26752}
\BIBentrySTDinterwordspacing

\bibitem[Zheng et~al.(2024)Zheng, Chiang, Sheng, Li, Zhuang, Wu, Zhuang, Li, Lin, Xing, Gonzalez, Stoica, and Zhang]{zheng2024lmsys}
\BIBentryALTinterwordspacing
L.~Zheng, W.-L. Chiang, Y.~Sheng, T.~Li, S.~Zhuang, Z.~Wu, Y.~Zhuang, Z.~Li, Z.~Lin, E.~Xing, J.~E. Gonzalez, I.~Stoica, and H.~Zhang, ``{LMSYS-Chat-1M: A Large-Scale Real-World LLM Conversation Dataset},'' in \emph{International Conference on Learning Representations}, B.~Kim, Y.~Yue, S.~Chaudhuri, K.~Fragkiadaki, M.~Khan, and Y.~Sun, Eds., vol. 2024, 2024, pp. 22\,225--22\,257. [Online]. Available: \url{https://proceedings.iclr.cc/paper_files/paper/2024/file/5f9bfdfe3685e4ccdbc0e7fb29cccf2a-Paper-Conference.pdf}
\BIBentrySTDinterwordspacing

\bibitem[Han et~al.(2024)Han, Rao, Ettinger, Jiang, Lin, Lambert, Choi, and Dziri]{han2024wildguard}
\BIBentryALTinterwordspacing
S.~Han, K.~Rao, A.~Ettinger, L.~Jiang, B.~Y. Lin, N.~Lambert, Y.~Choi, and N.~Dziri, ``{WildGuard: Open One-stop Moderation Tools for Safety Risks, Jailbreaks, and Refusals of LLMs},'' in \emph{Advances in Neural Information Processing Systems}, A.~Globerson, L.~Mackey, D.~Belgrave, A.~Fan, U.~Paquet, J.~Tomczak, and C.~Zhang, Eds., vol.~37.\hskip 1em plus 0.5em minus 0.4em\relax Curran Associates, Inc., 2024, pp. 8093--8131. [Online]. Available: \url{https://proceedings.neurips.cc/paper_files/paper/2024/file/0f69b4b96a46f284b726fbd70f74fb3b-Paper-Datasets_and_Benchmarks_Track.pdf}
\BIBentrySTDinterwordspacing

\bibitem[Shen et~al.(2024)Shen, Chen, Backes, Shen, and Zhang]{shen2024anything}
\BIBentryALTinterwordspacing
X.~Shen, Z.~Chen, M.~Backes, Y.~Shen, and Y.~Zhang, ``{“Do Anything Now”: Characterizing and Evaluating In-The-Wild Jailbreak Prompts on Large Language Models},'' in \emph{Proceedings of the 2024 on ACM SIGSAC Conference on Computer and Communications Security}, ser. CCS '24.\hskip 1em plus 0.5em minus 0.4em\relax ACM, Dec. 2024, pp. 1671--1685. [Online]. Available: \url{http://dx.doi.org/10.1145/3658644.3670388}
\BIBentrySTDinterwordspacing

\bibitem[Wei et~al.(2023)Wei, Haghtalab, and Steinhardt]{wei2023jailbroken}
\BIBentryALTinterwordspacing
A.~Wei, N.~Haghtalab, and J.~Steinhardt, ``{Jailbroken: How Does LLM Safety Training Fail?}'' in \emph{Advances in Neural Information Processing Systems}, A.~Oh, T.~Naumann, A.~Globerson, K.~Saenko, M.~Hardt, and S.~Levine, Eds., vol.~36.\hskip 1em plus 0.5em minus 0.4em\relax Curran Associates, Inc., 2023, pp. 80\,079--80\,110. [Online]. Available: \url{https://proceedings.neurips.cc/paper_files/paper/2023/file/fd6613131889a4b656206c50a8bd7790-Paper-Conference.pdf}
\BIBentrySTDinterwordspacing

\bibitem[Deng et~al.(2024)Deng, Zhang, Pan, and Bing]{deng2024multilingual}
\BIBentryALTinterwordspacing
Y.~Deng, W.~Zhang, S.~J. Pan, and L.~Bing, ``{Multilingual Jailbreak Challenges in Large Language Models},'' in \emph{International Conference on Learning Representations}, B.~Kim, Y.~Yue, S.~Chaudhuri, K.~Fragkiadaki, M.~Khan, and Y.~Sun, Eds., vol. 2024, 2024, pp. 24\,634--24\,651. [Online]. Available: \url{https://proceedings.iclr.cc/paper_files/paper/2024/file/6b396f766a50e0853a5164e68048540c-Paper-Conference.pdf}
\BIBentrySTDinterwordspacing

\bibitem[Russinovich et~al.(2025)Russinovich, Salem, and Eldan]{russinovich2025great}
M.~Russinovich, A.~Salem, and R.~Eldan, ``{Great, now write an article about that: the crescendo multi-turn LLM jailbreak attack},'' in \emph{Proceedings of the 34th USENIX Conference on Security Symposium}, ser. SEC '25.\hskip 1em plus 0.5em minus 0.4em\relax USA: USENIX Association, 2025.

\bibitem[Glukhov et~al.(2024)Glukhov, Shumailov, Gal, Papernot, and Papyan]{glukhov2024position}
\BIBentryALTinterwordspacing
D.~Glukhov, I.~Shumailov, Y.~Gal, N.~Papernot, and V.~Papyan, ``{Position: Fundamental Limitations of {LLM} Censorship Necessitate New Approaches},'' in \emph{Proceedings of the 41st International Conference on Machine Learning}, ser. Proceedings of Machine Learning Research, R.~Salakhutdinov, Z.~Kolter, K.~Heller, A.~Weller, N.~Oliver, J.~Scarlett, and F.~Berkenkamp, Eds., vol. 235.\hskip 1em plus 0.5em minus 0.4em\relax PMLR, 21--27 Jul 2024, pp. 15\,767--15\,787. [Online]. Available: \url{https://proceedings.mlr.press/v235/glukhov24a.html}
\BIBentrySTDinterwordspacing

\bibitem[{Anthropic}(2026)]{anthropic2026detecting}
\BIBentryALTinterwordspacing
{Anthropic}, ``{Detecting and Countering Misuse of {AI}: {September} 2026},'' Anthropic Threat Intelligence Report, Sep. 2026, accessed 2026-10-06. [Online]. Available: \url{https://www.anthropic.com/threat-intelligence-report-september-2026}
\BIBentrySTDinterwordspacing

\bibitem[Bursztein et~al.(2019)Bursztein, Clarke, DeLaune, Elifff, Hsu, Olson, Shehan, Thakur, Thomas, and Bright]{bursztein2019rethinking}
\BIBentryALTinterwordspacing
E.~Bursztein, E.~Clarke, M.~DeLaune, D.~M. Elifff, N.~Hsu, L.~Olson, J.~Shehan, M.~Thakur, K.~Thomas, and T.~Bright, ``{Rethinking the Detection of Child Sexual Abuse Imagery on the Internet},'' in \emph{The World Wide Web Conference}, ser. WWW '19.\hskip 1em plus 0.5em minus 0.4em\relax ACM, May 2019, pp. 2601--2607. [Online]. Available: \url{http://dx.doi.org/10.1145/3308558.3313482}
\BIBentrySTDinterwordspacing

\bibitem[{Internet Watch Foundation}(2023)]{iwf2023ai}
\BIBentryALTinterwordspacing
{Internet Watch Foundation}, ``{How {AI} Is Being Abused to Create Child Sexual Abuse Imagery},'' Internet Watch Foundation report (public version), Oct. 2023, accessed 2026-10-06. [Online]. Available: \url{https://www.iwf.org.uk/media/q4zll2ya/iwf-ai-csam-report_public-oct23v1.pdf}
\BIBentrySTDinterwordspacing

\bibitem[Pacheco et~al.(2021)Pacheco, Hui, Torres-Lugo, Truong, Flammini, and Menczer]{pacheco2021uncovering}
\BIBentryALTinterwordspacing
D.~Pacheco, P.-M. Hui, C.~Torres-Lugo, B.~T. Truong, A.~Flammini, and F.~Menczer, ``{Uncovering Coordinated Networks on Social Media: Methods and Case Studies},'' \emph{Proceedings of the International AAAI Conference on Web and Social Media}, vol.~15, no.~1, pp. 455--466, 2021. [Online]. Available: \url{https://ojs.aaai.org/index.php/ICWSM/article/view/18075}
\BIBentrySTDinterwordspacing

\bibitem[Tamkin et~al.(2024)Tamkin, McCain, Handa, Durmus, Lovitt, Rathi, Huang, Mountfield, Hong, Ritchie, Stern, Clarke, Goldberg, Sumers, Mueller, McEachen, Mitchell, Carter, Clark, Kaplan, and Ganguli]{tamkin2024clio}
\BIBentryALTinterwordspacing
A.~Tamkin, M.~McCain, K.~Handa, E.~Durmus, L.~Lovitt, A.~Rathi, S.~Huang, A.~Mountfield, J.~Hong, S.~Ritchie, M.~Stern, B.~Clarke, L.~Goldberg, T.~R. Sumers, J.~Mueller, W.~McEachen, W.~Mitchell, S.~Carter, J.~Clark, J.~Kaplan, and D.~Ganguli, ``{{Clio}: Privacy-Preserving Insights into Real-World {AI} Use},'' arXiv preprint arXiv:2412.13678, 2024. [Online]. Available: \url{https://arxiv.org/abs/2412.13678v1}
\BIBentrySTDinterwordspacing

\bibitem[Gill et~al.(2026)Gill, Isak, and Dressman]{gill2026binaryshield}
\BIBentryALTinterwordspacing
W.~Gill, N.~Isak, and M.~Dressman, ``{BinaryShield: Cross-Service Threat Intelligence in LLM Services using Privacy-Preserving Fingerprints},'' in \emph{2026 IEEE Conference on Secure and Trustworthy Machine Learning (SaTML)}.\hskip 1em plus 0.5em minus 0.4em\relax IEEE, Mar. 2026, p. 103–118. [Online]. Available: \url{http://dx.doi.org/10.1109/satml68715.2026.00015}
\BIBentrySTDinterwordspacing

\bibitem[Kale et~al.(2026)Kale, Portnoff, Thaker, Simpson, Wang, Kuo, Yadav, and Smith]{kale2026position}
\BIBentryALTinterwordspacing
N.~Kale, R.~S. Portnoff, P.~Thaker, M.~Simpson, R.~Wang, K.~Kuo, C.~Yadav, and V.~Smith, ``{Position: Preventing {AI}-Generated {CSAM} Necessitates New Approaches to {AI} Safety},'' in \emph{Proceedings of the 43rd International Conference on Machine Learning}, ser. Proceedings of Machine Learning Research, T.~Zhang, M.~Dudik, M.~Jaggi, A.~Agarwal, S.~Li, D.~Schuurmans, J.~Zhu, F.~Berkenkamp, H.~Dong, and A.~Bietti, Eds., vol. 306.\hskip 1em plus 0.5em minus 0.4em\relax PMLR, 06--11 Jul 2026, pp. 170\,798--170\,818. [Online]. Available: \url{https://proceedings.mlr.press/v306/kale26a.html}
\BIBentrySTDinterwordspacing

\bibitem[Steiger et~al.(2021)Steiger, Bharucha, Venkatagiri, Riedl, and Lease]{steiger2021psychological}
\BIBentryALTinterwordspacing
M.~Steiger, T.~J. Bharucha, S.~Venkatagiri, M.~J. Riedl, and M.~Lease, ``{The Psychological Well-Being of Content Moderators: The Emotional Labor of Commercial Moderation and Avenues for Improving Support},'' in \emph{Proceedings of the 2021 CHI Conference on Human Factors in Computing Systems}, ser. CHI ’21.\hskip 1em plus 0.5em minus 0.4em\relax ACM, May 2021, p. 1–14. [Online]. Available: \url{http://dx.doi.org/10.1145/3411764.3445092}
\BIBentrySTDinterwordspacing

\bibitem[Newman(2006)]{newman2006modularity}
\BIBentryALTinterwordspacing
M.~E.~J. Newman, ``{Modularity and community structure in networks},'' \emph{Proceedings of the National Academy of Sciences}, vol. 103, no.~23, p. 8577–8582, 2006. [Online]. Available: \url{http://dx.doi.org/10.1073/pnas.0601602103}
\BIBentrySTDinterwordspacing

\bibitem[Blondel et~al.(2008)Blondel, Guillaume, Lambiotte, and Lefebvre]{blondel2008fast}
\BIBentryALTinterwordspacing
V.~D. Blondel, J.-L. Guillaume, R.~Lambiotte, and E.~Lefebvre, ``{Fast unfolding of communities in large networks},'' \emph{Journal of Statistical Mechanics: Theory and Experiment}, vol. 2008, no.~10, p. P10008, Oct. 2008. [Online]. Available: \url{http://dx.doi.org/10.1088/1742-5468/2008/10/P10008}
\BIBentrySTDinterwordspacing

\bibitem[Traag et~al.(2019)Traag, Waltman, and van Eck]{traag2019louvain}
\BIBentryALTinterwordspacing
V.~A. Traag, L.~Waltman, and N.~J. van Eck, ``{From {Louvain} to {Leiden}: guaranteeing well-connected communities},'' \emph{Scientific Reports}, vol.~9, no.~1, p. 5233, 2019. [Online]. Available: \url{https://doi.org/10.1038/s41598-019-41695-z}
\BIBentrySTDinterwordspacing

\bibitem[Agrawal et~al.(2026)Agrawal, Tan, Soylu, Ziems, Khare, Opsahl-Ong, Singhvi, Shandilya, Ryan, Jiang, Potts, Sen, Dimakis, Stoica, Klein, Zaharia, and Khattab]{agrawal2026gepa}
\BIBentryALTinterwordspacing
L.~A. Agrawal, S.~Tan, D.~Soylu, N.~Ziems, R.~Khare, K.~Opsahl-Ong, A.~Singhvi, H.~Shandilya, M.~J. Ryan, M.~Jiang, C.~Potts, K.~Sen, A.~Dimakis, I.~Stoica, D.~Klein, M.~Zaharia, and O.~Khattab, ``{{GEPA}: Reflective Prompt Evolution Can Outperform Reinforcement Learning},'' in \emph{International Conference on Learning Representations}, C.~Vondrick, B.~Hariharan, C.~Raffel, L.~Pinto, D.~Yang, and A.~Faust, Eds., vol. 2026, 2026, pp. 8479--8565. [Online]. Available: \url{https://proceedings.iclr.cc/paper_files/paper/2026/hash/0e9e708b6f48e14fd0ac29e167413f76-Abstract-Conference.html}
\BIBentrySTDinterwordspacing

\bibitem[Zhao et~al.(2024)Zhao, Ren, Hessel, Cardie, Choi, and Deng]{zhao2024wildchat}
\BIBentryALTinterwordspacing
W.~Zhao, X.~Ren, J.~Hessel, C.~Cardie, Y.~Choi, and Y.~Deng, ``{WildChat: 1M ChatGPT Interaction Logs in the Wild},'' in \emph{International Conference on Learning Representations}, B.~Kim, Y.~Yue, S.~Chaudhuri, K.~Fragkiadaki, M.~Khan, and Y.~Sun, Eds., vol. 2024, 2024, pp. 34\,590--34\,605. [Online]. Available: \url{https://proceedings.iclr.cc/paper_files/paper/2024/file/9421261e06f1a63a352b068f1ac90609-Paper-Conference.pdf}
\BIBentrySTDinterwordspacing

\bibitem[{Allen Institute for AI}(2025)]{allenai2025wildchat}
\BIBentryALTinterwordspacing
{Allen Institute for AI}, ``{WildChat-4.8M},'' Hugging Face dataset, Aug. 2025, accessed 2026-10-06. [Online]. Available: \url{https://huggingface.co/datasets/allenai/WildChat-4.8M}
\BIBentrySTDinterwordspacing

\bibitem[Vera et~al.(2025)Vera, Dua, Zhang, Salz, Mullins, Panyam, Smoot, Naim, Zou, Chen, Cer, Lisak, Choi, Gonzalez, Sanseviero, Cameron, Ballantyne, Black, Chen, Wang, Li, Martins, Lee, Sherwood, Ji, Wu, Zheng, Singh, Sharma, Sreepathihalli, Jain, Elarabawy, Co, Doumanoglou, Samari, Hora, Potetz, Kim, Alfonseca, Moiseev, Han, Gomez, Ábrego, Zhang, Hui, Han, Gill, Chen, Chen, Shanbhogue, Boratko, Suganthan, Duddu, Mariserla, Ariafar, Zhang, Zhang, Baumgartner, Goenka, Qiu, Dabral, Walker, Rao, Khawaja, Zhou, Ren, Xia, Chen, Chen, Dong, Ding, Visin, Liu, Zhang, Kenealy, Casbon, Kumar, Mesnard, Gleicher, Brick, Lacombe, Roberts, Yin, Sung, Hoffmann, Warkentin, Joulin, Duerig, and Seyedhosseini]{vera2025embeddinggemmapowerfullightweighttext}
\BIBentryALTinterwordspacing
H.~S. Vera, S.~Dua, B.~Zhang, D.~Salz, R.~Mullins, S.~R. Panyam, S.~Smoot, I.~Naim, J.~Zou, F.~Chen, D.~Cer, A.~Lisak, M.~Choi, L.~Gonzalez, O.~Sanseviero, G.~Cameron, I.~Ballantyne, K.~Black, K.~Chen, W.~Wang, Z.~Li, G.~Martins, J.~Lee, M.~Sherwood, J.~Ji, R.~Wu, J.~Zheng, J.~Singh, A.~Sharma, D.~Sreepathihalli, A.~Jain, A.~Elarabawy, A.~Co, A.~Doumanoglou, B.~Samari, B.~Hora, B.~Potetz, D.~Kim, E.~Alfonseca, F.~Moiseev, F.~Han, F.~P. Gomez, G.~H. Ábrego, H.~Zhang, H.~Hui, J.~Han, K.~Gill, K.~Chen, K.~Chen, M.~Shanbhogue, M.~Boratko, P.~Suganthan, S.~M.~K. Duddu, S.~Mariserla, S.~Ariafar, S.~Zhang, S.~Zhang, S.~Baumgartner, S.~Goenka, S.~Qiu, T.~Dabral, T.~Walker, V.~Rao, W.~Khawaja, W.~Zhou, X.~Ren, Y.~Xia, Y.~Chen, Y.-T. Chen, Z.~Dong, Z.~Ding, F.~Visin, G.~Liu, J.~Zhang, K.~Kenealy, M.~Casbon, R.~Kumar, T.~Mesnard, Z.~Gleicher, C.~Brick, O.~Lacombe, A.~Roberts, Q.~Yin, Y.~Sung, R.~Hoffmann, T.~Warkentin, A.~Joulin, T.~Duerig, and M.~Seyedhosseini, ``{EmbeddingGemma: Powerful and Lightweight Text
  Representations},'' 2025. [Online]. Available: \url{https://arxiv.org/abs/2509.20354}
\BIBentrySTDinterwordspacing

\bibitem[Eslami et~al.(2026)Eslami, Gaiduk, Krimmel, Milliken, Wang, and Bykov]{eslami2026diffusionpretraineddensecontextualembeddings}
\BIBentryALTinterwordspacing
S.~Eslami, M.~Gaiduk, M.~Krimmel, L.~Milliken, B.~Wang, and D.~Bykov, ``Diffusion-pretrained dense and contextual embeddings,'' 2026. [Online]. Available: \url{https://arxiv.org/abs/2602.11151}
\BIBentrySTDinterwordspacing

\bibitem[Feng et~al.(2022)Feng, Yang, Cer, Arivazhagan, and Wang]{feng-etal-2022-language}
\BIBentryALTinterwordspacing
F.~Feng, Y.~Yang, D.~Cer, N.~Arivazhagan, and W.~Wang, ``{Language-agnostic {BERT} Sentence Embedding},'' in \emph{Proceedings of the 60th Annual Meeting of the Association for Computational Linguistics (Volume 1: Long Papers)}, S.~Muresan, P.~Nakov, and A.~Villavicencio, Eds.\hskip 1em plus 0.5em minus 0.4em\relax Dublin, Ireland: Association for Computational Linguistics, May 2022, pp. 878--891. [Online]. Available: \url{https://aclanthology.org/2022.acl-long.62/}
\BIBentrySTDinterwordspacing

\bibitem[van~der Maaten and Hinton(2008)]{vandermaaten2008visualizing}
\BIBentryALTinterwordspacing
L.~van~der Maaten and G.~Hinton, ``{Visualizing Data using t-SNE},'' \emph{Journal of Machine Learning Research}, vol.~9, no.~86, pp. 2579--2605, 2008. [Online]. Available: \url{http://jmlr.org/papers/v9/vandermaaten08a.html}
\BIBentrySTDinterwordspacing

\bibitem[{SciPy Developers}(2026)]{scipyScipystatshypergeomx2014}
\BIBentryALTinterwordspacing
{SciPy Developers}, ``{scipy.stats.hypergeom --- {SciPy} v1.18.0 Manual},'' docs.scipy.org, 2026, accessed 2026-10-04. [Online]. Available: \url{https://docs.scipy.org/doc/scipy/reference/generated/scipy.stats.hypergeom.html}
\BIBentrySTDinterwordspacing

\bibitem[Bartroff et~al.(2022)Bartroff, Lorden, and Wang]{bartroff2022optimal}
\BIBentryALTinterwordspacing
J.~Bartroff, G.~Lorden, and L.~Wang, ``{Optimal and Fast Confidence Intervals for Hypergeometric Successes},'' \emph{The American Statistician}, vol.~77, no.~2, pp. 151--159, Oct. 2022. [Online]. Available: \url{http://dx.doi.org/10.1080/00031305.2022.2128421}
\BIBentrySTDinterwordspacing

\bibitem[Team et~al.(2026)Team, Abd, Aggarwal, Algayres, Andreev, Bachem, Ballantyne, Brick, Cărbune, Casbon, Chaturvedi, Chawla, Cotruta, Coucke, Culliton, Dadashi, Dixon, Elhawaty, Evci, Farabet, Ferret, Galgani, Girgin, Grill, Grootendorst, Guo, Hardin, He, Hernandez, Homburger, Hussenot, Ji, Joulin, Kamath, Kassraie, Lacombe, Lahoti, Liu, Martins, Martins, Matejovicova, Merhej, Momchev, Mondal, Mullins, Panyam, Pathak, Perrin, Pinto, Pot, Pouget, Ramé, Ramos, Reid, Rim, Rivière, Roth, Rouillard, Sanseviero, Sessa, Settle, Sinopalnikov, Smoot, Stanczyk, Steiner, Stewart, Tolstikhin, Tschannen, Tsitsulin, Vieillard, Wu, Xu, Yang, Yvinec, Zhang, Zhang, Zou, Aagnes, Abdelhamed, Adamek, Agrawal, Agrawal, Alabdulmohsin, Alayrac, Alon, Amarnath, Anand, Anastasiou, Ariafar, Aubet, Axiotis, Barbero, Barral, Bendebury, Bergmann, Bileschi, Black, Blondel, Borgeaud, Bražinskas, Burnell, Busa-Fekete, Cai, Calandriello, Cameron, Caucheteux, Chaabouni, Chadha, Chan, Chen, Chen, Chen, Chen, Cheng, hsiang Chien,
  Chinaev, Chou, Chu, Coleman, Consul, Conway-Rahman, Crowell, Cutler, Dani, Daruki, Das, Deutsch, Dikkala, Ding, Ding, Dodhia, Donhauser, Doshi, Dragan, Druinsky, Dua, Egyed, Eisenbud, Eppens, Fan, Fatemi, Fathullah, Feinberg, Ferev, Flennerhag, Fujimoto, Oliveira, Galatzer-Levy, Gante, Geisler, Ghosal, Girgis, von Glehn, Go, Gokhale, Grills, Gu, Gupta, Gupta, Guruganesh, Hadsell, Harkous, Harlalka, Hassabis, Hauth, Heyward, Hosseini, Hsia, Hsu, Huang, Huang, Hui, Hutter, I, Iliopoulos, Jain, Jawahar, Ji, Jin, Johnson, Joshi, Kandoor, Kang, Kavukcuoglu, Kazemi, Kenealy, Khalifa, Kirk, Korotkov, Kothawade, Kovalev, Kovelamudi, Kraft, Kumar, Kumar, Kuppam, Lannin, Lee, Lee, Lepikhin, Levkovitch, Li, Li, Liévin, Lin, Lin, Liu, Liu, Liu, Liu, Lobov, Lunayach, Ma, Madan, Maksai, Malmi, Matuszak, McDuff, Menghani, Mikuła, Mirylenka, Misiunas, Misra, Mitran, Mohamed, Mukha, Noland, O'Donnell, O'Donoghue, Olszewska, Orlando, Pan, Panigrahy, Parekh, Perez-Nieves, Park, Paskie, Peng, Petrini, Petrov, Pfeiffer, Piot,
  Plomecka, Poder, Ponce, Pramanik, Racz, Rajan, Ramanovich, Rao, Ritter, Rodrigues, Rosen, Rybiński, Sachdeva, Sander, Sathyanarayana, Savla, Schmidgall, Schuster, Scrivener, Seguin, Sellergren, Severyn, Shafran, Shah, Shahriari, Shangguan, Shenoy, Shenoy, Shivanna, Sho, Spangher, Stokowiec, Strother, Su, Sun, Sundararajan, Tacchetti, Taege, Tafti, Tarbouriech, Tekur, Thakoor, Thapa, Traverse, Treven, Tu, Tung, Çağlar Ünlü, Veličković, Venkat, Venkatesh, Venkiteswaran, Visin, Vitvitskyi, Vodrahalli, Wang, Wang, Warkentin, Wassenberg, Wieting, Wu, Xiao, Xu, Xu, Xue, Yadav, Yan, Yang, Yang, Yang, Ying, Yoo, Zadimoghaddam, Zafar, Zhang, Zhang, Zhang, Zhang, Zhao, Zhou, and Zou]{gemmateam2026gemma4technicalreport}
\BIBentryALTinterwordspacing
G.~Team, S.~E. Abd, V.~Aggarwal, R.~Algayres, A.~Andreev, O.~Bachem, I.~Ballantyne, C.~Brick, V.~Cărbune, M.~Casbon, M.~Chaturvedi, A.~Chawla, V.~Cotruta, A.~Coucke, P.~Culliton, R.~Dadashi, L.~Dixon, M.~Elhawaty, U.~Evci, C.~Farabet, J.~Ferret, F.~Galgani, S.~Girgin, J.-B. Grill, M.~Grootendorst, J.~Guo, C.~Hardin, Y.~He, S.~M. Hernandez, O.~Homburger, L.~Hussenot, J.~Ji, A.~Joulin, A.~Kamath, P.~Kassraie, O.~Lacombe, P.~Lahoti, G.~Liu, G.~Martins, L.~Martins, T.~Matejovicova, R.~Merhej, N.~Momchev, S.~Mondal, R.~Mullins, S.~R. Panyam, S.~Pathak, S.~Perrin, A.~S. Pinto, E.~Pot, A.~Pouget, A.~Ramé, S.~Ramos, D.~Reid, D.~Rim, M.~Rivière, K.~Roth, L.~Rouillard, O.~Sanseviero, P.~G. Sessa, S.~Settle, D.~Sinopalnikov, S.~Smoot, P.~Stanczyk, A.~Steiner, L.~Stewart, I.~Tolstikhin, M.~Tschannen, A.~Tsitsulin, N.~Vieillard, R.~Wu, P.~Xu, H.~Yang, E.~Yvinec, B.~Zhang, L.~Zhang, J.~Zou, N.~Aagnes, A.~Abdelhamed, J.~Adamek, S.~Agrawal, S.~Agrawal, I.~Alabdulmohsin, J.~B. Alayrac, U.~Alon, C.~Amarnath, A.~Anand,
  C.~Anastasiou, S.~Ariafar, F.-X. Aubet, K.~Axiotis, F.~Barbero, J.~Barral, A.~Bendebury, U.~Bergmann, S.~Bileschi, K.~Black, M.~Blondel, S.~Borgeaud, A.~Bražinskas, R.~Burnell, R.~Busa-Fekete, M.~Cai, D.~Calandriello, G.~Cameron, C.~Caucheteux, R.~Chaabouni, G.~Chadha, J.~Chan, B.~J. Chen, J.~Chen, L.~Chen, X.~Chen, D.~Cheng, T.~hsiang Chien, N.~Chinaev, Y.~Chou, Z.~Chu, B.~Coleman, P.~Consul, S.~Conway-Rahman, S.~Crowell, D.~Cutler, V.~Dani, S.~Daruki, A.~Das, D.~Deutsch, N.~Dikkala, L.~Ding, Q.~Ding, S.~Dodhia, K.~Donhauser, T.~Doshi, A.~Dragan, A.~Druinsky, S.~Dua, Z.~Egyed, D.~Eisenbud, D.~Eppens, C.~Fan, B.~Fatemi, Y.~Fathullah, V.~Feinberg, M.~Ferev, S.~Flennerhag, T.~Fujimoto, J.~G. Oliveira, I.~Galatzer-Levy, J.~Gante, S.~Geisler, S.~Ghosal, A.~M. Girgis, T.~von Glehn, A.~Go, A.~Gokhale, A.~Grills, Y.~Gu, M.~Gupta, P.~Gupta, G.~Guruganesh, R.~Hadsell, H.~Harkous, J.~Harlalka, D.~Hassabis, A.~Hauth, J.~Heyward, A.~Hosseini, C.-Y. Hsia, I.-H. Hsu, X.~Huang, Y.~Huang, K.~Hui, A.~Hutter, T.~I,
  F.~Iliopoulos, A.~Jain, G.~Jawahar, Z.~Ji, Q.~Jin, M.~Johnson, K.~Joshi, A.~Kandoor, W.-C. Kang, K.~Kavukcuoglu, M.~Kazemi, K.~Kenealy, A.~Khalifa, P.~Kirk, I.~Korotkov, S.~Kothawade, V.~Kovalev, N.~Kovelamudi, A.~Kraft, R.~Kumar, V.~Kumar, H.~Kuppam, J.~Lannin, C.-Y. Lee, S.~Lee, D.~Lepikhin, A.~Levkovitch, D.~Li, Q.~Li, V.~Liévin, E.~Lin, Z.~Lin, C.~Liu, T.~Liu, T.~Liu, X.~Liu, I.~Lobov, M.~Lunayach, M.~Ma, G.~Madan, A.~Maksai, E.~Malmi, M.~Matuszak, D.~McDuff, G.~Menghani, M.~Mikuła, D.~Mirylenka, K.~Misiunas, V.~Misra, A.~Mitran, K.~Mohamed, M.~Mukha, E.~Noland, J.~O'Donnell, B.~O'Donoghue, K.~Olszewska, B.~Orlando, W.~Pan, R.~Panigrahy, U.~Parekh, N.~Perez-Nieves, C.~Park, E.~Paskie, L.~Peng, B.~Petrini, S.~Petrov, J.~Pfeiffer, B.~Piot, M.~Plomecka, S.~Poder, O.~Ponce, A.~Pramanik, D.~Racz, A.~Rajan, M.~Ramanovich, A.~Rao, M.~Ritter, V.~Rodrigues, E.~Rosen, M.~Rybiński, N.~Sachdeva, M.~E. Sander, R.~Sathyanarayana, S.~Savla, S.~Schmidgall, T.~Schuster, G.~Scrivener, B.~Seguin, A.~Sellergren,
  A.~Severyn, I.~Shafran, D.~Shah, B.~Shahriari, Y.~Shangguan, A.~Shenoy, P.~Shenoy, R.~Shivanna, P.~Sho, L.~Spangher, W.~Stokowiec, T.~Strother, Y.~Su, Y.~Sun, M.~Sundararajan, A.~Tacchetti, M.~H. Taege, P.~Tafti, J.~Tarbouriech, C.~Tekur, S.~Thakoor, R.~Thapa, M.~Traverse, L.~Treven, T.~Tu, C.~T. Tung, Çağlar Ünlü, P.~Veličković, M.~P. Venkat, S.~G. Venkatesh, V.~Venkiteswaran, F.~Visin, A.~Vitvitskyi, K.~Vodrahalli, W.~Wang, X.~Wang, T.~Warkentin, J.~Wassenberg, J.~Wieting, C.~Wu, L.~Xiao, H.~Xu, Y.~Xu, F.~Xue, A.~Yadav, J.~Yan, A.~Yang, L.~Yang, M.-H. Yang, Z.~Ying, J.~H. Yoo, M.~Zadimoghaddam, S.~Zafar, F.~Zhang, J.~Zhang, J.~Zhang, X.~Zhang, C.~Zhao, D.~Zhou, and C.~Zou, ``{Gemma 4 Technical Report},'' 2026. [Online]. Available: \url{https://arxiv.org/abs/2607.02770}
\BIBentrySTDinterwordspacing

\bibitem[Zheng et~al.(2023)Zheng, Chiang, Sheng, Zhuang, Wu, Zhuang, Lin, Li, Li, Xing, Zhang, Gonzalez, and Stoica]{zheng2023judging}
\BIBentryALTinterwordspacing
L.~Zheng, W.-L. Chiang, Y.~Sheng, S.~Zhuang, Z.~Wu, Y.~Zhuang, Z.~Lin, Z.~Li, D.~Li, E.~Xing, H.~Zhang, J.~Gonzalez, and I.~Stoica, ``{Judging LLM-as-a-Judge with MT-Bench and Chatbot Arena},'' in \emph{Advances in Neural Information Processing Systems}, A.~Oh, T.~Naumann, A.~Globerson, K.~Saenko, M.~Hardt, and S.~Levine, Eds., vol.~36.\hskip 1em plus 0.5em minus 0.4em\relax Curran Associates, Inc., 2023, pp. 46\,595--46\,623. [Online]. Available: \url{https://proceedings.neurips.cc/paper_files/paper/2023/file/91f18a1287b398d378ef22505bf41832-Paper-Datasets_and_Benchmarks.pdf}
\BIBentrySTDinterwordspacing

\bibitem[Gilardi et~al.(2023)Gilardi, Alizadeh, and Kubli]{gilardi2023chatgpt}
\BIBentryALTinterwordspacing
F.~Gilardi, M.~Alizadeh, and M.~Kubli, ``{ChatGPT outperforms crowd workers for text-annotation tasks},'' \emph{Proceedings of the National Academy of Sciences}, vol. 120, no.~30, 2023. [Online]. Available: \url{http://dx.doi.org/10.1073/pnas.2305016120}
\BIBentrySTDinterwordspacing

\bibitem[Chang et~al.(2009)Chang, Gerrish, Wang, Boyd-graber, and Blei]{chang2009reading}
\BIBentryALTinterwordspacing
J.~Chang, S.~Gerrish, C.~Wang, J.~Boyd-graber, and D.~Blei, ``{Reading Tea Leaves: How Humans Interpret Topic Models},'' in \emph{Advances in Neural Information Processing Systems}, Y.~Bengio, D.~Schuurmans, J.~Lafferty, C.~Williams, and A.~Culotta, Eds., vol.~22.\hskip 1em plus 0.5em minus 0.4em\relax Curran Associates, Inc., 2009. [Online]. Available: \url{https://proceedings.neurips.cc/paper_files/paper/2009/file/f92586a25bb3145facd64ab20fd554ff-Paper.pdf}
\BIBentrySTDinterwordspacing

\bibitem[Rousseeuw(1987)]{rousseeuw1987silhouettes}
\BIBentryALTinterwordspacing
P.~J. Rousseeuw, ``{Silhouettes: A graphical aid to the interpretation and validation of cluster analysis},'' \emph{Journal of Computational and Applied Mathematics}, vol.~20, pp. 53--65, 1987. [Online]. Available: \url{https://www.sciencedirect.com/science/article/pii/0377042787901257}
\BIBentrySTDinterwordspacing

\bibitem[Jiang et~al.(2024)Jiang, Rao, Han, Ettinger, Brahman, Kumar, Mireshghallah, Lu, Sap, Choi, and Dziri]{jiang2024wildteaming}
\BIBentryALTinterwordspacing
L.~Jiang, K.~Rao, S.~Han, A.~Ettinger, F.~Brahman, S.~Kumar, N.~Mireshghallah, X.~Lu, M.~Sap, Y.~Choi, and N.~Dziri, ``{WildTeaming at Scale: From In-the-Wild Jailbreaks to (Adversarially) Safer Language Models},'' in \emph{Advances in Neural Information Processing Systems}, A.~Globerson, L.~Mackey, D.~Belgrave, A.~Fan, U.~Paquet, J.~Tomczak, and C.~Zhang, Eds., vol.~37.\hskip 1em plus 0.5em minus 0.4em\relax Curran Associates, Inc., 2024, pp. 47\,094--47\,165. [Online]. Available: \url{https://proceedings.neurips.cc/paper_files/paper/2024/file/54024fca0cef9911be36319e622cde38-Paper-Conference.pdf}
\BIBentrySTDinterwordspacing

\bibitem[Lin et~al.(2024)Lin, Cui, Liao, and Wang]{lin2024malla}
Z.~Lin, J.~Cui, X.~Liao, and X.~Wang, ``{Malla: demystifying real-world large language model integrated malicious services},'' in \emph{Proceedings of the 33rd USENIX Conference on Security Symposium}, ser. SEC '24.\hskip 1em plus 0.5em minus 0.4em\relax USA: USENIX Association, 2024.

\bibitem[Röttger et~al.(2024)Röttger, Kirk, Vidgen, Attanasio, Bianchi, and Hovy]{rottger2024xstest}
\BIBentryALTinterwordspacing
P.~Röttger, H.~Kirk, B.~Vidgen, G.~Attanasio, F.~Bianchi, and D.~Hovy, ``{XSTest: A Test Suite for Identifying Exaggerated Safety Behaviours in Large Language Models},'' in \emph{Proceedings of the 2024 Conference of the North American Chapter of the Association for Computational Linguistics: Human Language Technologies (Volume 1: Long Papers)}.\hskip 1em plus 0.5em minus 0.4em\relax Association for Computational Linguistics, 2024, pp. 5377--5400. [Online]. Available: \url{http://dx.doi.org/10.18653/v1/2024.naacl-long.301}
\BIBentrySTDinterwordspacing

\bibitem[Palla et~al.(2025)Palla, García, Hauff, Fabbri, Damianou, Lindström, Taber, and Lalmas]{palla2025policy}
\BIBentryALTinterwordspacing
K.~Palla, J.~L.~R. García, C.~Hauff, F.~Fabbri, A.~Damianou, H.~Lindström, D.~Taber, and M.~Lalmas, ``{Policy-as-Prompt: Rethinking Content Moderation in the Age of Large Language Models},'' in \emph{Proceedings of the 2025 ACM Conference on Fairness, Accountability, and Transparency}, ser. FAccT '25.\hskip 1em plus 0.5em minus 0.4em\relax ACM, 2025, pp. 840--854. [Online]. Available: \url{http://dx.doi.org/10.1145/3715275.3732054}
\BIBentrySTDinterwordspacing

\bibitem[Kumar et~al.(2024)Kumar, AbuHashem, and Durumeric]{kumar2024watch}
\BIBentryALTinterwordspacing
D.~Kumar, Y.~A. AbuHashem, and Z.~Durumeric, ``{Watch Your Language: Investigating Content Moderation with Large Language Models},'' \emph{Proceedings of the International AAAI Conference on Web and Social Media}, vol.~18, p. 865–878, May 2024. [Online]. Available: \url{http://dx.doi.org/10.1609/icwsm.v18i1.31358}
\BIBentrySTDinterwordspacing

\bibitem[Anderson et~al.(2007)Anderson, Fleizach, Savage, and Voelker]{anderson2007spamscatter}
\BIBentryALTinterwordspacing
D.~S. Anderson, C.~Fleizach, S.~Savage, and G.~M. Voelker, ``{Spamscatter: Characterizing Internet Scam Hosting Infrastructure},'' in \emph{16th USENIX Security Symposium (USENIX Security 07)}.\hskip 1em plus 0.5em minus 0.4em\relax Boston, MA: USENIX Association, Aug. 2007. [Online]. Available: \url{https://www.usenix.org/conference/16th-usenix-security-symposium/spamscatter-characterizing-internet-scam-hosting}
\BIBentrySTDinterwordspacing

\bibitem[Bayer et~al.(2009)Bayer, Comparetti, Hlauschek, Kr{\"{u}}gel, and Kirda]{bayer2009scalable}
\BIBentryALTinterwordspacing
U.~Bayer, P.~M. Comparetti, C.~Hlauschek, C.~Kr{\"{u}}gel, and E.~Kirda, ``{Scalable, Behavior-Based Malware Clustering},'' in \emph{Proceedings of the Network and Distributed System Security Symposium, {NDSS} 2009, San Diego, California, USA, 8th February - 11th February 2009}.\hskip 1em plus 0.5em minus 0.4em\relax The Internet Society, 2009. [Online]. Available: \url{https://www.ndss-symposium.org/ndss2009/scalable-behavior-based-malware-clustering/}
\BIBentrySTDinterwordspacing

\bibitem[Perdisci et~al.(2010)Perdisci, Lee, and Feamster]{perdisci2010behavioral}
\BIBentryALTinterwordspacing
R.~Perdisci, W.~Lee, and N.~Feamster, ``{Behavioral Clustering of HTTP-Based Malware and Signature Generation Using Malicious Network Traces},'' in \emph{Proceedings of the 7th {USENIX} Symposium on Networked Systems Design and Implementation, {NSDI} 2010, April 28-30, 2010, San Jose, CA, {USA}}.\hskip 1em plus 0.5em minus 0.4em\relax {USENIX} Association, 2010, pp. 391--404. [Online]. Available: \url{http://www.usenix.org/events/nsdi10/tech/full\_papers/perdisci.pdf}
\BIBentrySTDinterwordspacing

\bibitem[Beutel et~al.(2013)Beutel, Xu, Guruswami, Palow, and Faloutsos]{beutel2013copycatch}
\BIBentryALTinterwordspacing
A.~Beutel, W.~Xu, V.~Guruswami, C.~Palow, and C.~Faloutsos, ``{CopyCatch: stopping group attacks by spotting lockstep behavior in social networks},'' in \emph{Proceedings of the 22nd international conference on World Wide Web}, ser. WWW '13.\hskip 1em plus 0.5em minus 0.4em\relax ACM, May 2013, pp. 119--130. [Online]. Available: \url{http://dx.doi.org/10.1145/2488388.2488400}
\BIBentrySTDinterwordspacing

\bibitem[Cao et~al.(2014)Cao, Yang, Yu, and Palow]{cao2014uncovering}
\BIBentryALTinterwordspacing
Q.~Cao, X.~Yang, J.~Yu, and C.~Palow, ``{Uncovering Large Groups of Active Malicious Accounts in Online Social Networks},'' in \emph{Proceedings of the 2014 ACM SIGSAC Conference on Computer and Communications Security}, ser. CCS'14.\hskip 1em plus 0.5em minus 0.4em\relax ACM, Nov. 2014, pp. 477--488. [Online]. Available: \url{http://dx.doi.org/10.1145/2660267.2660269}
\BIBentrySTDinterwordspacing

\bibitem[Cinus et~al.(2025)Cinus, Minici, Luceri, and Ferrara]{cinus2025exposing}
\BIBentryALTinterwordspacing
F.~Cinus, M.~Minici, L.~Luceri, and E.~Ferrara, ``{Exposing Cross-Platform Coordinated Inauthentic Activity in the Run-Up to the 2024 {U.S.} Election},'' in \emph{Proceedings of the ACM on Web Conference 2025}, ser. WWW '25.\hskip 1em plus 0.5em minus 0.4em\relax Association for Computing Machinery, 2025, pp. 541--559. [Online]. Available: \url{https://doi.org/10.1145/3696410.3714698}
\BIBentrySTDinterwordspacing

\bibitem[Thiel and Hancock(2025)]{thiel2025identifying}
\BIBentryALTinterwordspacing
D.~Thiel and J.~Hancock, ``{Identifying and Eliminating CSAM in Generative ML Training Data and Models},'' 2025. [Online]. Available: \url{https://purl.stanford.edu/kh752sm9123}
\BIBentrySTDinterwordspacing

\bibitem[Wan et~al.(2024)Wan, Safavi, Jauhar, Kim, Counts, Neville, Suri, Shah, White, Yang, Andersen, Buscher, Joshi, and Rangan]{wan2024tnt}
\BIBentryALTinterwordspacing
M.~Wan, T.~Safavi, S.~K. Jauhar, Y.~Kim, S.~Counts, J.~Neville, S.~Suri, C.~Shah, R.~W. White, L.~Yang, R.~Andersen, G.~Buscher, D.~Joshi, and N.~Rangan, ``{{TnT-LLM}: Text Mining at Scale with Large Language Models},'' in \emph{Proceedings of the 30th ACM SIGKDD Conference on Knowledge Discovery and Data Mining}, ser. KDD '24.\hskip 1em plus 0.5em minus 0.4em\relax Association for Computing Machinery, 2024, pp. 5836--5847. [Online]. Available: \url{https://doi.org/10.1145/3637528.3671647}
\BIBentrySTDinterwordspacing

\bibitem[Chatterji et~al.(2025)Chatterji, Cunningham, Deming, Hitzig, Ong, Shan, and Wadman]{chatterji2025people}
\BIBentryALTinterwordspacing
A.~Chatterji, T.~Cunningham, D.~Deming, Z.~Hitzig, C.~Ong, C.~Y. Shan, and K.~Wadman, \emph{{How People Use ChatGPT}}, 2025. [Online]. Available: \url{http://dx.doi.org/10.3386/w34255}
\BIBentrySTDinterwordspacing

\bibitem[Gill et~al.(2025{\natexlab{a}})Gill, Cechmanek, Hutcherson, Rajamohan, Agarwal, Gulzar, Singh, and Dion]{gill2025advancingsemanticcachingllms}
\BIBentryALTinterwordspacing
W.~Gill, J.~Cechmanek, T.~Hutcherson, S.~Rajamohan, J.~Agarwal, M.~A. Gulzar, M.~Singh, and B.~Dion, ``{Advancing Semantic Caching for LLMs with Domain-Specific Embeddings and Synthetic Data},'' 2025. [Online]. Available: \url{https://arxiv.org/abs/2504.02268}
\BIBentrySTDinterwordspacing

\bibitem[Dong et~al.(2011)Dong, Moses, and Li]{dong2011efficient}
\BIBentryALTinterwordspacing
W.~Dong, C.~Moses, and K.~Li, ``{Efficient k-nearest neighbor graph construction for generic similarity measures},'' in \emph{Proceedings of the 20th international conference on World wide web}, ser. WWW '11.\hskip 1em plus 0.5em minus 0.4em\relax ACM, Mar. 2011, pp. 577--586. [Online]. Available: \url{http://dx.doi.org/10.1145/1963405.1963487}
\BIBentrySTDinterwordspacing

\bibitem[Wang et~al.(2021)Wang, Zhao, Zeng, and Yang]{wang2021fast}
\BIBentryALTinterwordspacing
H.~Wang, W.-L. Zhao, X.~Zeng, and J.~Yang, ``{Fast k-NN Graph Construction by GPU based NN-Descent},'' in \emph{Proceedings of the 30th ACM International Conference on Information \& Knowledge Management}, ser. CIKM '21.\hskip 1em plus 0.5em minus 0.4em\relax ACM, Oct. 2021, pp. 1929--1938. [Online]. Available: \url{http://dx.doi.org/10.1145/3459637.3482344}
\BIBentrySTDinterwordspacing

\bibitem[Patwary et~al.(2016)Patwary, Satish, Sundaram, Liu, Sadowski, Racah, Byna, Tull, Bhimji, Prabhat, and Dubey]{patwary2016panda}
\BIBentryALTinterwordspacing
M.~M.~A. Patwary, N.~R. Satish, N.~Sundaram, J.~Liu, P.~Sadowski, E.~Racah, S.~Byna, C.~Tull, W.~Bhimji, Prabhat, and P.~Dubey, ``{PANDA: Extreme Scale Parallel K-Nearest Neighbor on Distributed Architectures},'' in \emph{2016 IEEE International Parallel and Distributed Processing Symposium (IPDPS)}.\hskip 1em plus 0.5em minus 0.4em\relax IEEE, May 2016, pp. 494--503. [Online]. Available: \url{http://dx.doi.org/10.1109/IPDPS.2016.57}
\BIBentrySTDinterwordspacing

\bibitem[Manohar et~al.(2024)Manohar, Shen, Blelloch, Dhulipala, Gu, Simhadri, and Sun]{manohar2024parlayann}
\BIBentryALTinterwordspacing
M.~D. Manohar, Z.~Shen, G.~Blelloch, L.~Dhulipala, Y.~Gu, H.~V. Simhadri, and Y.~Sun, ``{ParlayANN: Scalable and Deterministic Parallel Graph-Based Approximate Nearest Neighbor Search Algorithms},'' in \emph{Proceedings of the 29th ACM SIGPLAN Annual Symposium on Principles and Practice of Parallel Programming}, ser. PPoPP '24.\hskip 1em plus 0.5em minus 0.4em\relax ACM, Feb. 2024, pp. 270--285. [Online]. Available: \url{http://dx.doi.org/10.1145/3627535.3638475}
\BIBentrySTDinterwordspacing

\bibitem[Bader and Madduri(2008)]{bader2008snap}
\BIBentryALTinterwordspacing
D.~A. Bader and K.~Madduri, ``{SNAP, Small-world Network Analysis and Partitioning: An open-source parallel graph framework for the exploration of large-scale networks},'' in \emph{2008 IEEE International Symposium on Parallel and Distributed Processing}.\hskip 1em plus 0.5em minus 0.4em\relax IEEE, Apr. 2008, pp. 1--12. [Online]. Available: \url{http://dx.doi.org/10.1109/IPDPS.2008.4536261}
\BIBentrySTDinterwordspacing

\bibitem[Que et~al.(2015)Que, Checconi, Petrini, and Gunnels]{que2015scalable}
\BIBentryALTinterwordspacing
X.~Que, F.~Checconi, F.~Petrini, and J.~A. Gunnels, ``{Scalable Community Detection with the Louvain Algorithm},'' in \emph{2015 IEEE International Parallel and Distributed Processing Symposium}.\hskip 1em plus 0.5em minus 0.4em\relax IEEE, May 2015, pp. 28--37. [Online]. Available: \url{http://dx.doi.org/10.1109/IPDPS.2015.59}
\BIBentrySTDinterwordspacing

\bibitem[Naim et~al.(2017)Naim, Manne, Halappanavar, and Tumeo]{naim2017community}
\BIBentryALTinterwordspacing
M.~Naim, F.~Manne, M.~Halappanavar, and A.~Tumeo, ``{Community Detection on the GPU},'' in \emph{2017 IEEE International Parallel and Distributed Processing Symposium (IPDPS)}.\hskip 1em plus 0.5em minus 0.4em\relax IEEE, May 2017, pp. 625--634. [Online]. Available: \url{http://dx.doi.org/10.1109/IPDPS.2017.16}
\BIBentrySTDinterwordspacing

\bibitem[Ghosh et~al.(2018)Ghosh, Halappanavar, Tumeo, Kalyanaraman, Lu, Chavarria-Miranda, Khan, and Gebremedhin]{ghosh2018distributed}
\BIBentryALTinterwordspacing
S.~Ghosh, M.~Halappanavar, A.~Tumeo, A.~Kalyanaraman, H.~Lu, D.~Chavarria-Miranda, A.~Khan, and A.~Gebremedhin, ``{Distributed Louvain Algorithm for Graph Community Detection},'' in \emph{2018 IEEE International Parallel and Distributed Processing Symposium (IPDPS)}.\hskip 1em plus 0.5em minus 0.4em\relax IEEE, May 2018, pp. 885--895. [Online]. Available: \url{http://dx.doi.org/10.1109/IPDPS.2018.00098}
\BIBentrySTDinterwordspacing

\bibitem[Wang et~al.(2025)Wang, Lin, Li, Wang, Meng, Liu, Tian, and Zhong]{wang2025swift}
\BIBentryALTinterwordspacing
Z.~Wang, X.~Lin, X.~Li, P.~Wang, Z.~Meng, H.~Liu, C.~Tian, and S.~Zhong, ``{Swift Unfolding of Communities: GPU-Accelerated Louvain Algorithm},'' in \emph{Proceedings of the 30th ACM SIGPLAN Annual Symposium on Principles and Practice of Parallel Programming}, ser. PPoPP '25.\hskip 1em plus 0.5em minus 0.4em\relax ACM, Feb. 2025, pp. 441--454. [Online]. Available: \url{http://dx.doi.org/10.1145/3710848.3710884}
\BIBentrySTDinterwordspacing

\bibitem[Gilbert and Madduri(2026)]{gilbert2026gpu}
\BIBentryALTinterwordspacing
M.~S. Gilbert and K.~Madduri, ``{GPU-Accelerated Multilevel Graph Clustering: A Parallel Perspective on Louvain and Leiden},'' in \emph{2026 IEEE International Parallel and Distributed Processing Symposium (IPDPS)}.\hskip 1em plus 0.5em minus 0.4em\relax IEEE, May 2026, pp. 87--99. [Online]. Available: \url{http://dx.doi.org/10.1109/ipdps65963.2026.00020}
\BIBentrySTDinterwordspacing

\bibitem[Aminabadi et~al.(2022)Aminabadi, Rajbhandari, Awan, Li, Li, Zheng, Ruwase, Smith, Zhang, Rasley, and He]{aminabadi2022deepspeed}
\BIBentryALTinterwordspacing
R.~Y. Aminabadi, S.~Rajbhandari, A.~A. Awan, C.~Li, D.~Li, E.~Zheng, O.~Ruwase, S.~Smith, M.~Zhang, J.~Rasley, and Y.~He, ``{DeepSpeed- Inference: Enabling Efficient Inference of Transformer Models at Unprecedented Scale},'' in \emph{SC22: International Conference for High Performance Computing, Networking, Storage and Analysis}.\hskip 1em plus 0.5em minus 0.4em\relax IEEE, Nov. 2022, pp. 1--15. [Online]. Available: \url{http://dx.doi.org/10.1109/sc41404.2022.00051}
\BIBentrySTDinterwordspacing

\bibitem[Frantar et~al.(2025)Frantar, Castro, Chen, Hoefler, and Alistarh]{frantar2025marlin}
\BIBentryALTinterwordspacing
E.~Frantar, R.~L. Castro, J.~Chen, T.~Hoefler, and D.~Alistarh, ``{MARLIN: Mixed-Precision Auto-Regressive Parallel Inference on Large Language Models},'' in \emph{Proceedings of the 30th ACM SIGPLAN Annual Symposium on Principles and Practice of Parallel Programming}, ser. PPoPP '25.\hskip 1em plus 0.5em minus 0.4em\relax ACM, Feb. 2025, pp. 239--251. [Online]. Available: \url{http://dx.doi.org/10.1145/3710848.3710871}
\BIBentrySTDinterwordspacing

\bibitem[Yao et~al.(2024)Yao, Anthony, Shafi, Subramoni, and DK~Panda]{yao2024exploiting}
\BIBentryALTinterwordspacing
J.~Yao, Q.~Anthony, A.~Shafi, H.~Subramoni, and D.~K. DK~Panda, ``{Exploiting Inter-Layer Expert Affinity for Accelerating Mixture-of-Experts Model Inference},'' in \emph{2024 IEEE International Parallel and Distributed Processing Symposium (IPDPS)}.\hskip 1em plus 0.5em minus 0.4em\relax IEEE, May 2024, pp. 915--925. [Online]. Available: \url{http://dx.doi.org/10.1109/ipdps57955.2024.00086}
\BIBentrySTDinterwordspacing

\bibitem[Yuan et~al.(2026)Yuan, Ma, and Talati]{yuan2026moe}
\BIBentryALTinterwordspacing
Y.~Yuan, L.~Ma, and N.~Talati, ``{MoE-Lens: Towards the Hardware Limit of High-Throughput MoE LLM Serving Under Resource Constraints},'' in \emph{Proceedings of the 35th International Symposium on High-Performance Parallel and Distributed Computing}, ser. HPDC '26.\hskip 1em plus 0.5em minus 0.4em\relax ACM, 2026, pp. 415--429. [Online]. Available: \url{http://dx.doi.org/10.1145/3806645.3807594}
\BIBentrySTDinterwordspacing

\bibitem[Ye et~al.(2025)Ye, Cernuda, Maurya, Sun, Kougkas, and Nicolae]{ye2025characterizing}
\BIBentryALTinterwordspacing
J.~Ye, J.~Cernuda, A.~Maurya, X.-H. Sun, A.~Kougkas, and B.~Nicolae, ``{Characterizing the Behavior and Impact of KV Caching on Transformer Inferences Under Concurrency},'' in \emph{2025 IEEE International Parallel and Distributed Processing Symposium (IPDPS)}.\hskip 1em plus 0.5em minus 0.4em\relax IEEE, 2025, pp. 1191--1202. [Online]. Available: \url{http://dx.doi.org/10.1109/ipdps64566.2025.00108}
\BIBentrySTDinterwordspacing

\bibitem[Gill et~al.(2025{\natexlab{b}})Gill, Elidrisi, Kalapatapu, Ahmed, Anwar, and Gulzar]{gill2025meancache}
\BIBentryALTinterwordspacing
W.~Gill, M.~Elidrisi, P.~Kalapatapu, A.~Ahmed, A.~Anwar, and M.~A. Gulzar, ``{MeanCache: User-Centric Semantic Caching for LLM Web Services},'' in \emph{2025 IEEE International Parallel and Distributed Processing Symposium (IPDPS)}.\hskip 1em plus 0.5em minus 0.4em\relax IEEE, 2025, pp. 1298--1310. [Online]. Available: \url{http://dx.doi.org/10.1109/ipdps64566.2025.00117}
\BIBentrySTDinterwordspacing

\end{thebibliography}

\end{document}